\pdfoutput=1

\documentclass[10pt,twocolumn,letterpaper]{article}

\usepackage[pagenumbers]{cvpr}   

\usepackage{algorithm}
\usepackage{algpseudocode}
\usepackage{colortbl}
\usepackage{placeins}
\definecolor{refrow}{gray}{0.93}

\newcommand{\sugatabstyle}{%
  \setlength{\aboverulesep}{0pt}%
  \setlength{\belowrulesep}{0pt}%
  \renewcommand{\arraystretch}{1.15}%
}

\newcommand{\cpair}[2]{\makebox[0.88em][r]{#1}\hspace{0.55pt}$|$\hspace{0.55pt}\makebox[0.88em][l]{#2}}
\newcommand{\cpairavg}[2]{\makebox[1.62em][r]{#1}\hspace{0.55pt}$|$\hspace{0.55pt}\makebox[1.62em][l]{#2}}
\newcommand{\spair}[2]{\makebox[1.00em][r]{#1}\hspace{0.8pt}$|$\hspace{0.8pt}\makebox[1.00em][l]{#2}}
\newcommand{\spairavg}[2]{\makebox[1.75em][r]{#1}\hspace{0.8pt}$|$\hspace{0.8pt}\makebox[1.75em][l]{#2}}

\definecolor{cvprblue}{rgb}{0.21,0.49,0.74}
\usepackage[breaklinks,colorlinks,allcolors=cvprblue]{hyperref}

\def\confName{CVPR}
\def\confYear{2027}

\title{SuGA: Surgical Gradient Alignment for Multi-Task Robot Learning}

\author{
Aditya Dutt$^{1}$ \quad
Rong Xue$^{1}$ \quad
Benjamin J Kolligs$^{1}$ \quad
Junjie Ye$^{1,2}$ \quad
Yuliang Guo$^{1}$\\[0.4em]
$^{1}$Maven Robotics \qquad $^{2}$University of Southern California\\[0.35em]
{\tt\small \url{https://yuliangguo.github.io/suga}}
}

\begin{document}
\maketitle


\begin{abstract}
Robotic foundation models require post-training for contact-rich manipulation, ideally in one multi-task policy instead of per-task specialists. Yet simply pooling task data often collapses precision skills and leaves positive transfer unrealized. Analyzing how cross-task gradients interact during post-training reveals two properties. First, transfer flips sign across action-denoising noise levels: tasks that aid coarse motion at high noise can interfere with fine control at low noise. Second, transfer differs across vision, language, and action modules: tasks cooperating in one module can clash in another, while larger modules mask these local clashes in the whole-model gradient. Guided by these findings, we present \textbf{SuGA} (\textbf{Su}rgical \textbf{G}radient \textbf{A}lignment), an online post-training framework with zero inference overhead. On the forward pass, a constrained controller jointly schedules task probabilities and per-task noise distributions without degrading individual tasks. On the backward pass, module-wise gradient gating and task-routed LoRA damp conflicting trunk updates and isolate task-specific adaptations only where modules clash. Across $\pi_{0.5}$, ABC-DiT, and 5B XR-1, SuGA closes 51\%--95\% of the simulation specialist gap on conflicting skills and gains up to 12.8 points over joint fine-tuning under visual randomization with zero added parameters. On physical bimanual robots, SuGA raises success from 20.0\% to 55.0\% on $\pi_{0.5}$ and from 55.0\% to 66.7\% on XR-1, where it outperforms single-task specialists on every task.

\end{abstract}


\section{Introduction}
\label{sec:intro}

\begin{figure}[t]
    \centering
    \includegraphics[width=\linewidth]{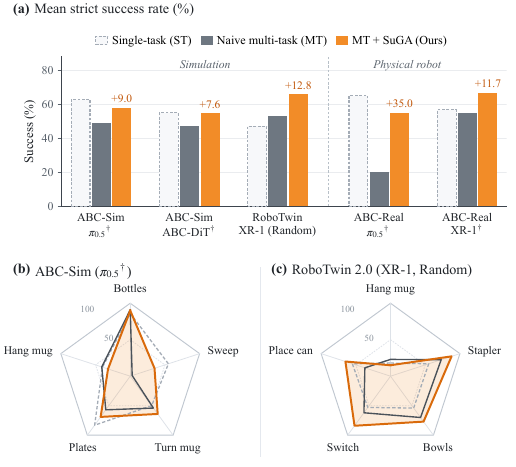}
    \caption{
    \textbf{SuGA resolves multi-task conflict and amplifies cross-task synergy across backbones and Sim/Real benchmarks} (${}^{\dagger}$RTC; Random: domain-randomized).
    \textbf{(a)} Naive multi-task fine-tuning (\emph{MT}) drops sharply below single-task specialists (\emph{ST}) when tasks clash, where SuGA recovers 51\%--95\% of the deficit (+35.0 on physical $\pi_{0.5}^{\dagger}$). When pretraining scale or data pooling prevents collapse, SuGA unlocks large gains beyond both \emph{MT} and \emph{ST} (+12.8/+18.8 on RoboTwin XR-1 with $0$ added parameters; +10.0 over \emph{ST} on physical XR-1$^{\dagger}$).
    \textbf{(b)} Under task conflict on ABC-Sim ($\pi_{0.5}^{\dagger}$), SuGA rescues collapsed skills (\emph{Sweep}: $2\%\!\to\!35\%$) and tops \emph{ST} on \emph{Turn mug} ($64\%$).
    \textbf{(c)} Under visual randomization on RoboTwin~2.0 (XR-1), parameter-free SuGA reverses \emph{MT}'s \emph{Place can} drop ($37\%\!\to\!65\%$) and surpasses \emph{ST} across four of five tasks.
    }
    \label{fig:multitask-gap}
\end{figure}

Robotic foundation models generalize across diverse scenes and
skills~\cite{brohan2023rt2,team2024octo,kim2024openvla,black2025pi0,black2025pi05,bjorck2025gr00t,cai2026xiaomi0,ye2026zsight}
through large-scale pretraining on teleoperated robot
demonstrations~\cite{zhao2023learning,o2024open,khazatsky2024droid}, handheld
manipulation trajectories~\cite{chi2024universal,lin2025datascaling,generalist2025gen0,generalist2026gen1,xiaomi2026robotics1},
and human egocentric
videos~\cite{grauman2022ego4d,kareer2025egomimic,dyna2026dyna2,ye2026datapyr}.
Yet reliable physical deployment still demands post-training on target
embodiments to master contact-rich, millimeter-tolerance
manipulation~\cite{liu2025rdt,kim2025openvlaoft,barreiros2025lbm,allshire2026abc,pares2026demystifying}.
Real-world workstations execute multiple skills sequentially, making it
impractical to swap multi-billion-parameter specialist checkpoints.
Consolidating target skills via multi-task post-training is thus essential,
but standard fine-tuning treats pooled tasks uniformly without accounting for
how their updates interact.

Uniform post-training fails in two ways (\cref{fig:multitask-gap}). When
heterogeneous skills compete over shared representations, naive multi-task
fine-tuning (\emph{MT}) suffers severe negative transfer relative to single-task
specialists (\emph{ST}). Joint post-training drops mean success by up to 19
points across five tasks in ABC-Sim~\cite{allshire2026abc} on
$\pi_{0.5}$~\cite{black2025pi05} and ABC-DiT~\cite{allshire2026abc} (collapsing
\emph{Sweep} to $\le 2\%$), and by 45 points on physical ABC-Real
hardware~\cite{i2rt2025yam,allshire2026abc} ($0\%$ on mid-air pen insertion and
bottle-cap unscrewing). Conversely, even when a broad 5B multi-embodiment prior
(XR-1~\cite{xiaomi2026robotics1}) or multi-task data pooling under heavy visual
randomization (RoboTwin~2.0~\cite{chen2026robotwin}) prevents aggregate
collapse, uniform sampling still causes sharp per-task regressions (up to $-26$
points in simulation and $-10$ points on physical \emph{Lego} and \emph{Caps})
and leaves shared motor transfer unrealized.

\begin{figure*}[t]
    \centering
    \includegraphics[width=\textwidth]{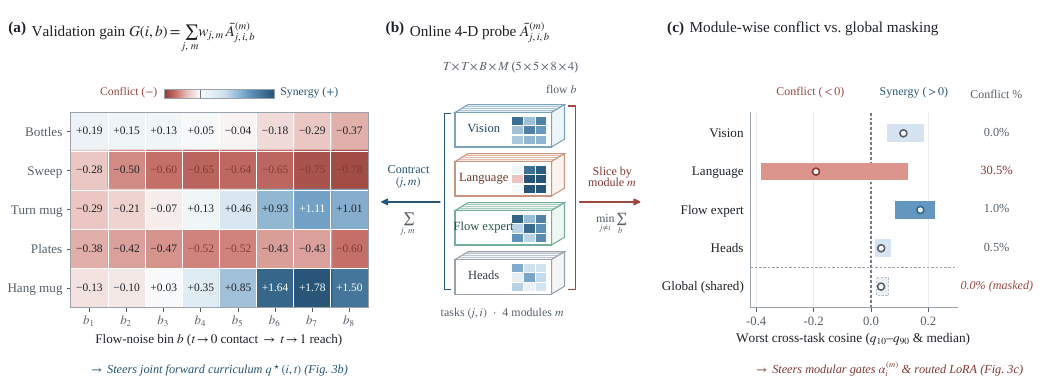}
    \caption{\textbf{Two contractions of one online 4-D gradient-alignment probe provide explicit forward and backward surgical guidance} (20k-step ABC-Sim $\pi_{0.5}$ checkpoint across $T=5$ tasks, $B=8$ flow bins, and $M=4$ modules).
    \textbf{(a)} Contracting target tasks $j$ and modules $m$ yields the 2-D validation gain $G(i,b)=\sum_{j,m} w_{j,m}\bar{A}^{(m)}_{j,i,b}$: transfer flips sign across flow noise (\emph{Turn mug} and \emph{Hang mug} surge to $+1.11$ and $+1.78$ in $b_6$--$b_8$ while clashing at low noise), motivating \emph{joint task--flow forward scheduling} (\cref{fig:adaptive-sampling}b).
    \textbf{(b)} Online 4-D alignment tensor $\{\bar{A}^{(m)}_{j,i,b}\}$ evaluated every $K$ steps from shared probe gradients (\cref{eq:module-influence}).
    \textbf{(c)} Slicing by module $m$ (final module layers L26/L17 and heads) exposes sharp localized conflict in \emph{Language} ($30.5\%$ vs.\ $\le 1.0\%$ in \emph{Vision}, \emph{Flow expert}, and \emph{Heads}) that \emph{Global (shared)} concatenation masks to $0.0\%$, motivating \emph{task$\times$module backward gating and routed LoRA} (\cref{fig:adaptive-sampling}c).}
    \label{fig:gradient-alignment}
\end{figure*}

To understand what drives both outcomes, we analyze first-order cross-task
gradient alignment~\cite{yu2020gradient,fan2024doge,fan2024dga} across
flow-noise levels and functional modules in diffusion and flow-matching
policies~\cite{lipman2023flow,chi2023diffusion} (\cref{fig:gradient-alignment}).
Measuring how candidate task--flow updates affect held-out task losses reveals
two bottlenecks. First, cross-task transfer \emph{flips sign across flow noise
and modules}: \emph{Turn mug} and \emph{Hang mug} flip from negative low-noise
transfer to strong high-noise donor synergy (\cref{fig:gradient-alignment}a)
while precision skills require low-noise refinement, and cooperate in the
\emph{Flow expert} ($1.0\%$ conflict) and \emph{Vision}/\emph{Heads} ($\le
0.5\%$) yet clash sharply in \emph{Language} ($30.5\%$ conflict,
\cref{fig:gradient-alignment}c).
Reweighting tasks or learning a shared noise marginal thus cancels opposing
preferences. Second, global parameter concatenation \emph{masks module-localized
conflict to $0.0\%$} (\cref{fig:gradient-alignment}c) because vision and action
gradients dominate the global dot product. Across backbones and benchmarks,
pretraining coverage, task compatibility, and domain gap induce three
post-training regimes: in-domain synergy, localized conflict under broad priors,
and multi-module conflict under domain shift. Neither uniform sharing nor static
freezing handles all three.

Guided by this diagnosis, we introduce \textbf{SuGA}
(\textbf{Su}rgical \textbf{G}radient \textbf{A}lignment), an online
post-training framework that coordinates input scheduling and modular updates
without altering the flow objective or test-time ODE integration
(\cref{fig:adaptive-sampling}). On the \emph{forward pass} (\emph{forward
task--flow surgery}, \cref{fig:adaptive-sampling}a,b), a constrained
KL-regularized dual controller jointly optimizes task probabilities $p^\star(i)$
and \emph{task-conditional} flow-noise densities $\pi^\star(t\mid i)$ under
per-task no-regression constraints, steering
donor tasks toward synergistic noise levels without starving precision
refinement. On the \emph{backward pass} (\emph{backward modular surgery},
\cref{fig:adaptive-sampling}a,c),
non-negative curriculum weights $q^\star(i,b)\geq 0$ alone cannot cancel
opposing gradient directions inside conflicted modules, while un-gated adapters
leave the shared trunk exposed and hard
insulation~\cite{driess2025knowledge} blocks positive transfer. SuGA therefore
pairs lightweight task-routed
LoRA~\cite{hu2022lora,tian2024hydralora,liang2025gainlora,tian2026mtlora} with
online \emph{module-wise} gradient gates
$\alpha^{(m)}_i$~\cite{chen2020just,shi2023recon}: soft gates damp conflicting updates on the
shared trunk $W_m$ as private branches absorb task-specific residuals, and
remain fully open ($\alpha^{(m)}_i=1$, down to zero added parameters) when
modules cooperate.

Across $\pi_{0.5}$, ABC-DiT, and 5B XR-1 on simulated (ABC-Sim, RoboTwin~2.0)
and physical (ABC-Real) bimanual workstations, SuGA adapts across regimes at
$1\%$--$6\%$ probe wall-time cost and zero inference latency overhead. In
cooperative settings under heavy visual randomization (RoboTwin~2.0), the
\emph{forward controller alone} lifts success by up to +12.8 points over
\emph{MT} (+18.8 over \emph{ST}) with zero added parameters. Under localized
conflict (ABC-DiT), adapting only conflict-flagged modules ($+0.15\%$ active
parameters) recovers 93\% of the specialist gap. Under broad multi-module
conflict, neither forward scheduling nor backward adaptation suffices alone,
whereas \emph{full SuGA} ($4.1\times$--$5.0\times$ smaller than separate
specialists) recovers 51\%--95\% of the specialist gap in simulation. On
physical hardware, SuGA raises success from 20.0\% to 55.0\% on $\pi_{0.5}$ and
from 55.0\% to 66.7\% on XR-1, where it surpasses dedicated specialists across
all three physical tasks.

In summary, our contributions include:
\begin{itemize}
    \item \textbf{Gradient diagnosis of multi-task post-training:} Identifies
    sign-flipping transfer across denoising noise levels, globally masked module
    conflicts, and three actionable post-training regimes.
    \item \textbf{Surgical Gradient Alignment (SuGA):} Couples constrained
    joint task--flow scheduling with online module-wise trunk gating and
    lightweight task-routed LoRA at zero inference overhead.
    \item \textbf{Sim-to-physical validation:} Rescues collapsed precision
    skills and surpasses single-task specialists in both synergistic and
    physical settings across $\pi_{0.5}$, ABC-DiT, and 5B XR-1 in one policy.
\end{itemize}


\section{Related Work}
\label{sec:related-work}

\paragraph{Multi-task optimization, data mixing, and parameter routing.}
Multi-task learning in vision~\cite{zamir2018taskonomy,liu2019end,vandenhende2020mti,nishi2024joint,ye2024diffusionmtl,lin2026nexusflow}
and language modeling~\cite{xie2023doremi,chen2023skillit,fan2024doge,fan2024dga,chen2025aioli,fan2025grape,gualdoni2026dynamics}
addresses task interference along two main lines. Optimization and data-mixing
methods rescale or project per-step
gradients~\cite{chen2018gradnorm,sener2018multi,yu2020gradient,chen2020just,liu2021conflict,navon2022multi}
or reweight discrete training domains via cross-task gradient
alignment~\cite{fan2024doge,fan2024dga,fan2025grape,gualdoni2026dynamics}.
Because they aggregate gradients over global parameter vectors under
deterministic or autoregressive losses, they miss both sign-flipping transfer
across continuous flow noise and module-localized conflicts masked by global
norms. Architectural approaches instead isolate conflicting updates through
branching~\cite{shi2023recon}, VLM gradient
insulation~\cite{driess2025knowledge}, routed LoRA
experts~\cite{hu2022lora,wu2024mole,tian2024hydralora,agiza2024mtlora,liang2025gainlora,tian2026mtlora},
or task-specific
heads~\cite{liu2019end,team2024octo,wang2024hpt,xiaomi2026robotics1}, but
static routing neither steers data sampling toward cross-task synergy nor
protects shared trunk weights dynamically when modules clash. SuGA connects
input scheduling and modular routing around a single periodic
gradient-alignment probe across task--flow cells and network modules. This
shared signal drives constrained joint task--flow sampling on the forward pass
and pairs online module-wise trunk gating with task-routed LoRA on the backward
pass.

\paragraph{Timestep conflict and noise scheduling in diffusion and flow policies.}
In single-objective diffusion and flow training, conflicting gradients across
distant noise levels have motivated non-uniform loss weights, adaptive timestep
samplers~\cite{choi2022perception,hang2023efficient,go2023addressing,kim2025adaptive,wang2025speed},
and flow-straightening
regularizers~\cite{lipman2023flow,liu2023flow,yang2024consistency,domingo2025adjoint,khan2026isokinetic}.
In robotic imitation learning, recent works restrict post-training or
co-training to hand-tuned low- or high-noise intervals selected via costly
sweeps for a single target
skill~\cite{chi2023diffusion,pares2026demystifying,wei2026ambient}. Fixed
cutoffs, however, require per-workload tuning, and any task-shared noise
schedule cancels opposing donor and recipient preferences across skills. SuGA
instead optimizes task probabilities and task-conditional flow-noise schedules
online without manual interval sweeps, while keeping the standard flow loss and
test-time ODE solver unchanged.


\section{Method}
\label{sec:method}

\textbf{SuGA} (\textbf{Su}rgical \textbf{G}radient \textbf{A}lignment) governs
multi-task post-training of diffusion and flow policies in a closed online loop
without modifying the per-sample denoising loss or test-time inference
(\cref{fig:adaptive-sampling}a). Every $K$ steps, a lightweight probe evaluates
first-order gradient alignment between candidate task--flow training cells and
held-out target tasks across functional modules, updating a 4-D alignment
tensor $\{\bar{A}^{(m)}_{j,i,b}\}$
(\cref{sec:problem-setup,sec:gradient-influence}, \cref{fig:gradient-alignment}b).
Two contractions of this tensor drive coordinated interventions: \emph{forward
task--flow surgery} (\cref{sec:joint-controller}, \cref{fig:gradient-alignment}a,
\cref{fig:adaptive-sampling}b), a constrained dual controller that adapts task
probabilities $p^\star(i)$ and per-task flow-noise densities $\pi^\star(t\mid i)$
to maximize cross-task synergy without task regression; and \emph{backward
modular surgery} (\cref{sec:conflict-routed-adaptation},
\cref{fig:gradient-alignment}c, \cref{fig:adaptive-sampling}c), which pairs
online task$\times$module trunk gates $\alpha^{(m)}_i$ with task-routed LoRA to
isolate residual module-level conflicts. Proofs and continuous-time extensions
appear in \cref{app:method-details}, and closed-loop diagnostics and overhead
analyses in \cref{app:analysis}.

\subsection{Problem setup}
\label{sec:problem-setup}

Let $\{\mathcal{D}^{\mathrm{tr}}_i\}_{i=1}^{T}$ and
$\{\mathcal{D}^{\mathrm{val}}_j\}_{j=1}^{T}$ denote the training and held-out
validation splits for $T$ target tasks, where $i$ indexes a source training
task and $j$ indexes a held-out evaluation task. Given an observation--action
chunk pair $(o,a)$, flow time $t\in[0,1]$, and Gaussian noise
$\epsilon\sim\mathcal{N}(0,I)$, a rectified flow policy interpolates the noisy
action $a_t=(1-t)a+t\epsilon$ and minimizes the velocity-matching loss
\begin{equation}
    a_t=(1-t)a+t\epsilon,\qquad
    \ell_\theta(o,a,t,\epsilon)
    =\left\lVert v_\theta(a_t,t,o)-(\epsilon-a)\right\rVert_2^2.
    \label{eq:flow-loss}
\end{equation}
Our formulation applies directly to other diffusion or flow parameterizations by
substituting \cref{eq:flow-loss} with the corresponding denoising loss.

\begin{figure*}[t]
    \centering
    \includegraphics[width=\textwidth]{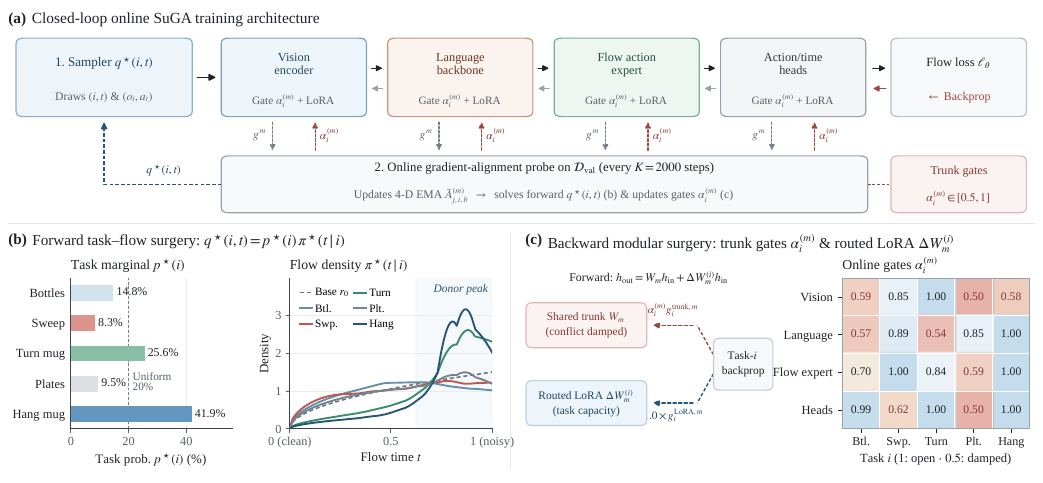}
    \caption{\textbf{Overview of SuGA: closed-loop online training via joint task--flow scheduling and modular gradient gating.}
    \textbf{(a)} Closed-loop online architecture: sampled task-$i$ observations $o_i$ and noisy actions $a_t$ pass through the four policy modules to compute the flow loss $\ell_\theta$ (\cref{eq:flow-loss}); every $K$ steps, the online probe on $\mathcal{D}_{\mathrm{val}}$ updates the 4-D EMA tensor $\bar{A}^{(m)}_{j,i,b}$ to drive both (b) and (c).
    \textbf{(b)} Forward task--flow surgery: the constrained controller adapts task probabilities $p^\star(i)$ (left) and task-conditional flow-time densities $\pi^\star(t\mid i)$ (right) relative to $q_0$.
    \textbf{(c)} Backward modular surgery: each module $m$ pairs shared weights $W_m$ with task-routed LoRA $\Delta W_m^{(i)}$ (left), scaling shared-trunk gradients $g^{\mathrm{trunk},m}_i$ by the online gate $\alpha^{(m)}_i\in[\alpha_{\min},1]$ while keeping LoRA gradients $g^{\mathrm{LoRA},m}_i$ unattenuated (right: $4\times 5$ gates, $\alpha_{\min}=0.5$).}
    \label{fig:adaptive-sampling}
\end{figure*}

Let $p_0(i)$ denote the baseline sampling probability of task $i$ and $r_0(t)$
denote the policy's default flow-time density (with cumulative distribution
function $F_0$). To resolve alignment and schedule sampling across noise levels,
we partition flow time into $B$ disjoint equal-quantile bins
$\{\mathcal{B}_b\}_{b=1}^{B}$ ($B=8$ by default), yielding the factorized
baseline distribution over task--flow cells $(i,b)$:
\begin{equation}
    q_0(i,b)=p_0(i)\,r_0(b),\qquad
    r_0(b)=\int_{\mathcal{B}_b}r_0(t)\,dt.
    \label{eq:baseline-joint}
\end{equation}
Keeping $r_0(b)$ explicit allows our controller to operate atop non-uniform
default noise schedules (such as the transformed $\mathrm{Beta}(1.5,1)$ prior in
$\pi_{0.5}$~\cite{black2025pi05}) while anchoring curriculum updates to the
pretrained policy's native time distribution. We also partition the shared
backbone parameters into functional modules
$\theta=\{\theta_m\}_{m\in\mathcal{M}}$ (for example,
$\mathcal{M}=\{\text{Vision}, \text{Language}, \text{Flow expert},
\text{Heads}\}$ on $\pi_{0.5}$; \cref{fig:adaptive-sampling}a) to measure
gradient alignment both globally and within each module.

\subsection{Task--flow gradient alignment}
\label{sec:gradient-influence}

To quantify how updates drawn from $(i,b)$ and applied across $\{\theta_m\}$
help or hurt each target skill, consider a small step $-\eta g^{\mathrm{tr}}$
along a candidate training gradient: a first-order Taylor expansion changes
task $j$'s held-out loss by $\Delta
L^{\mathrm{val}}_j \approx -\eta(g^{\mathrm{val}}_j)^\top g^{\mathrm{tr}}$, so
positive inner products predict synergistic transfer whereas negative inner
products diagnose destructive interference (\cref{app:influence-derivation}).
Because flow-matching supervision shifts from fine contact ($t\!\to\!0$) to
coarse reach ($t\!\to\!1$), we first resolve this inner product across
task--flow cells before decomposing it across modules. Every $K$ optimizer
steps, we evaluate one shared-parameter training gradient per task--flow cell
$(i,b)$ and one validation gradient per held-out task $j$:
\begin{align}
    g^{\mathrm{tr}}_{i,b}
    &=
    \nabla_\theta\,
    \mathbb{E}_{\substack{(o,a)\sim\mathcal{D}^{\mathrm{tr}}_i\\
                          t\sim r_0(\cdot\mid\mathcal{B}_b),\,\epsilon}}
    [\ell_\theta(o,a,t,\epsilon)],
    \label{eq:training-gradient}\\
    g^{\mathrm{val}}_j
    &=
    \nabla_\theta\,
    \mathbb{E}_{\substack{(o,a)\sim\mathcal{D}^{\mathrm{val}}_j\\
                          t\sim r_0,\,\epsilon}}
    [\ell_\theta(o,a,t,\epsilon)].
    \label{eq:validation-gradient}
\end{align}
Drawing validation flow time in \cref{eq:validation-gradient} from the fixed
prior $r_0$ via quantile stratification $t_n=F_0^{-1}(u_n)$ on fixed held-out
episodes keeps the target stationary and low-variance as the curriculum adapts
(\cref{app:probe-sampling}). Evaluating all $T$ validation and $TB$ training
gradients requires only $T+TB$ additive backward passes, with vision/language
prefix caching across the $B$ bins keeping wall-time overhead minimal
(\cref{app:efficiency}, \cref{tab:training-speed-overhead}).

Normalizing by task $j$'s validation gradient norm defines the whole-model
\emph{task--flow gradient alignment} between source cell $(i,b)$ and target task $j$,
\begin{equation}
    A_{j,i,b}
    =
    \frac{(g^{\mathrm{val}}_j)^\top g^{\mathrm{tr}}_{i,b}}
         {\lVert g^{\mathrm{val}}_j\rVert_2+\varepsilon},
    \label{eq:gradient-influence}
\end{equation}
smoothed across probe steps via an exponential moving average (EMA)
$\bar{A}_{j,i,b}$. Dividing by $\lVert g^{\mathrm{val}}_j\rVert_2$ places scores
on a comparable directional scale across target tasks $j$ while retaining the
step magnitude of $g^{\mathrm{tr}}_{i,b}$ ($\Delta L^{\mathrm{val}}_j \approx
-\eta\lVert g^{\mathrm{val}}_j\rVert_2 A_{j,i,b}$). Under any joint curriculum
$q(i,b)\in\Delta^{TB}$ over the $T\times B$ source cells, averaging
$\bar{A}_{j,i,b}$ over $(i,b)$ yields task $j$'s expected first-order validation
gain:
\begin{equation}
    G_j(q)=\sum_{i=1}^{T}\sum_{b=1}^{B}q(i,b)\,\bar{A}_{j,i,b}.
    \label{eq:predicted-gain}
\end{equation}
Because validation gain flips sign across both source tasks $i$ and flow bins
$b$ (\cref{fig:gradient-alignment}a), maximizing
$G_j(q)$ requires \emph{joint} $(i,b)$ forward scheduling rather than separate
task or time marginals (\cref{sec:joint-controller}).

Whole-model alignment $A_{j,i,b}$ alone, however, sums inner products across all
modules, $(g^{\mathrm{val}}_j)^\top g^{\mathrm{tr}}_{i,b}=\sum_{m\in\mathcal{M}}
(g^{\mathrm{val},m}_j)^\top g^{\mathrm{tr},m}_{i,b}$, allowing higher-norm
vision and action trunks to mask severe VLM clashes ($30.5\%$ conflict in
\emph{Language} hidden at $0.0\%$ globally; \cref{fig:gradient-alignment}c).
Slicing the same cached probe gradients by $\theta_m$ yields module-wise
alignment at zero extra backward cost:
\begin{equation}
    A^{(m)}_{j,i,b}
    =
    \frac{(g^{\mathrm{val},m}_j)^\top g^{\mathrm{tr},m}_{i,b}}
         {\lVert g^{\mathrm{val},m}_j\rVert_2+\varepsilon},
    \label{eq:module-influence}
\end{equation}
smoothed via EMA $\bar{A}^{(m)}_{j,i,b}$. Together, $\{\bar{A}^{(m)}_{j,i,b}\}$
forms a $T\times T\times B\times M$ probe tensor (\cref{fig:gradient-alignment}b)
whose two contractions directly govern SuGA's forward and backward passes:
contracting over $(j,m)$ with $w_{j,m}=w_j\lVert g^{\mathrm{val},m}_j\rVert_2/\lVert g^{\mathrm{val}}_j\rVert_2$
recovers the 2-D cell validation gain
$G(i,b)=\sum_{j,m}w_{j,m}\bar{A}^{(m)}_{j,i,b}=\sum_j w_j\bar{A}_{j,i,b}$
(\cref{fig:gradient-alignment}a, \cref{sec:joint-controller}), while slicing by
module $m$ exposes masked local clashes to drive backward gating
(\cref{fig:gradient-alignment}c, \cref{sec:conflict-routed-adaptation}).

\subsection{Joint task--flow curriculum controller}
\label{sec:joint-controller}

Acting on the forward probe contraction (\cref{fig:gradient-alignment}a,
\cref{fig:adaptive-sampling}b), our controller optimizes a joint distribution
over task--flow cells $\Delta^{TB}=\{q:q(i,b)\geq0,\ \sum_{i,b}q(i,b)=1\}$
rather than independent task and time marginals. At each probe step, we maximize
expected validation gain $\sum_{j=1}^T w_j G_j(q)=\sum_{i,b}q(i,b)\,G(i,b)$ via
the constrained convex program
\begin{equation}
\begin{aligned}
    q^\star=\underset{q\in\Delta^{TB}}{\operatorname{arg\,max}}\quad&
    \sum_{j=1}^{T}w_jG_j(q)
    -\tau\,D_{\mathrm{KL}}(q\Vert q_0)\\
    \text{subject to}\quad&
    G_j(q)\geq G_j(q_0)-\delta_j,\qquad j=1,\ldots,T .
\end{aligned}
\label{eq:controller-primal}
\end{equation}
Here $w_j\geq0$ ($\sum_jw_j=1$, uniform by default) weights the target tasks,
and $\tau>0$ penalizes KL divergence
$D_{\mathrm{KL}}(q\Vert q_0)=\sum_{i,b}q(i,b)\log(q(i,b)/q_0(i,b))$ from the
baseline sampler $q_0$ to prevent curriculum collapse. The threshold
$\delta_j\geq0$ bounds the tolerated one-step regression on task $j$, where
$\delta_j=0$ enforces strict predicted no-regression on every task. Because
$q=q_0$ satisfies all constraints, \cref{eq:controller-primal} is always
feasible.

By Lagrangian duality, this $TB$-dimensional constrained program reduces to a
smooth convex minimization over just $T$ non-negative multipliers
$\mu\in\mathbb{R}^T_{\geq0}$. Let $c_j=G_j(q_0)-\delta_j$ and define the
dual-weighted cell utility $\phi_\mu(i,b)$ and partition function $Z_\mu$:
\begin{align}
    \phi_\mu(i,b)
    &=\frac{1}{\tau}\sum_{j=1}^{T}(w_j+\mu_j)\bar{A}_{j,i,b},\\
    Z_\mu
    &=\sum_{i,b}q_0(i,b)\exp\!\left(\phi_\mu(i,b)\right).
\end{align}
For any multiplier vector $\mu$, the optimal distribution is a closed-form
Gibbs tilt of the baseline sampler,
\begin{equation}
    q_\mu(i,b)
    =\frac{q_0(i,b)\exp(\phi_\mu(i,b))}{Z_\mu},
    \label{eq:gibbs-controller}
\end{equation}
with optimal multipliers $\mu^\star$ minimizing the convex dual objective
\begin{equation}
    \mu^\star
    =
    \underset{\mu\geq0}{\operatorname{arg\,min}}\;
    \tau\log Z_\mu-\sum_{j=1}^{T}\mu_jc_j,
    \qquad q^\star=q_{\mu^\star}.
    \label{eq:controller-dual}
\end{equation}
The dual gradient equals the constraint slack,
$\partial D/\partial\mu_j=G_j(q_\mu)-c_j$, so \cref{eq:controller-dual} solves
in milliseconds via bound-constrained quasi-Newton optimization
(\cref{app:controller-derivation}). Any task $j$ threatened with regression
receives $\mu_j^\star>0$, which upweights cells $(i,b)$ that align positively
with task $j$.

\paragraph{Exact curriculum realization.}
\label{sec:curriculum-realization}
Factorizing $q^\star(i,b)$ yields an adapted task marginal $p^\star(i)$ and a
task-conditional flow-bin distribution $\pi^\star(b\mid i)$:
\begin{equation}
    p^\star(i)=\sum_{b=1}^{B} q^\star(i,b),\qquad
    \pi^\star(b\mid i)=\frac{q^\star(i,b)}{p^\star(i)}.
    \label{eq:conditional-sampler}
\end{equation}
Each training sample draws $i\sim p^\star(i)$, $b\sim\pi^\star(\cdot\mid i)$,
and $t\sim r_0(\cdot\mid\mathcal{B}_b)$, inducing the task-conditional density
$\pi^\star(t\mid i)=\pi^\star(b(t)\mid i)\,r_0(t)/r_0(b(t))$
(\cref{fig:adaptive-sampling}a,b). Decoupling task exposure from flow-time
supervision routes donor skills (\eg, \emph{Hang mug}, \emph{Turn mug}) toward
higher-noise bins where their velocity updates aid other tasks while preserving
low-noise refinement on precision skills (\cref{app:schedule-dynamics},
\cref{fig:flow-time-schedule,fig:temporal-evolution}). We omit importance
weights $q_0/q^\star$ because shifting the expected gradient toward
$G_j(q^\star)$ is the intended curriculum effect; if any numerical or KKT
slackness check fails, the sampler reverts to $q_0$
(\cref{app:controller-derivation,app:alternative-time-representations}).

\subsection{Modular gradient gating and routed adaptation}
\label{sec:conflict-routed-adaptation}

\begin{algorithm}[t]
\caption{SuGA: Surgical Gradient Alignment}
\label{alg:suga}
\small
\begin{algorithmic}[1]
\Require Splits $\{\mathcal{D}^{\mathrm{tr}}_i,\mathcal{D}^{\mathrm{val}}_j\}_{i,j=1}^T$, prior $q_0(i,b)$, modules $\mathcal{M}$
\State Attach routed LoRA $W_m^{(i)}=W_m+\Delta W_m^{(i)}$ \hfill\eqref{eq:routed-lora}
\State Initialize $q^\star\gets q_0$ and gates $\alpha^{(m)}_i\gets 1$
\For{step $s=1,\ldots,S$}
    \If{$s \bmod K = 0$}
        \State Probe $g^{\mathrm{tr}}_{i,b}, g^{\mathrm{val}}_j$; update $\bar{A}_{j,i,b}, \bar{A}^{(m)}_{j,i,b}$ \hfill\eqref{eq:gradient-influence},\eqref{eq:module-influence}
        \State \textbf{Forward:} Solve dual $\to p^\star(i), \pi^\star(b\mid i)$ \hfill\eqref{eq:controller-dual},\eqref{eq:conditional-sampler}
        \State \textbf{Backward:} Update gates $\alpha^{(m)}_i$ from $\tilde{r}^{(m)}_i$ \hfill\eqref{eq:module-conflict},\eqref{eq:module-selection}
    \EndIf
    \State Draw $i\sim p^\star(i)$, $(o,a)\sim\mathcal{D}^{\mathrm{tr}}_i$, $b\sim\pi^\star(\cdot\mid i)$, $t\sim r_0(\cdot\mid\mathcal{B}_b)$
    \State Forward loss $\ell_\theta(o,a,t,\epsilon)$ with $W_m^{(i)}$ \hfill\eqref{eq:flow-loss}
    \State Backward: $g^{\mathrm{trunk},m}_i\gets\alpha^{(m)}_i g^{\mathrm{trunk},m}_i$; update $W_m,\Delta W_m^{(i)}$
\EndFor
\end{algorithmic}
\end{algorithm}

In cooperative regimes, forward curriculum sampling $q^\star(i,b)$ alone
harvests cross-task synergy with zero added parameters. Under sharp task
competition, however, \emph{non-negative weights $q^\star(i,b)\geq 0$ cannot
cancel opposing gradient directions} inside individual modules where cross-task
inner products remain negative across flow bins
(\cref{fig:gradient-alignment}c)~\cite{shi2023recon,driess2025knowledge}.
Attaching routed adapters alone~\cite{hu2022lora,liang2025gainlora,tian2026mtlora}
leaves the shared trunk $W_m$ exposed to these opposing updates, restricting
adaptation to fixed module subsets leaves unadapted modules vulnerable as
conflict shifts over training, and a single global gate overlooks cross-module
masking. SuGA therefore pairs online task$\times$module gradient
gating~\cite{chen2020just,shi2023recon} with
task-routed LoRA across $m\in\mathcal{M}$ (\cref{fig:adaptive-sampling}a,c)---attached
across all four modules by default ($+1.0\%$--$4.2\%$ active parameters),
restricted to conflict-diagnosed modules for economical adaptation ($+0.15\%$),
or omitted altogether ($0\%$) when modules align
(\cref{app:conflict-diagnostics,app:econ-ablation}).

Acting on the module-sliced probe (\cref{fig:gradient-alignment}b,c) by
integrating $\bar{A}^{(m)}_{j,i,b}$ (\cref{eq:module-influence}) over flow bins
$b$ under the active conditional schedule $\pi^\star(b\mid i)$
(\cref{eq:conditional-sampler}), we prevent source task $i$ from degrading any
other task in module $m$ via its worst-other-task alignment, normalized by the
root-mean-square across tasks:
\begin{equation}
\begin{aligned}
    r^{(m)}_i
    &=
    \min_{j\neq i}\sum_{b=1}^{B}\pi^\star(b\mid i)\,\bar{A}^{(m)}_{j,i,b},\\
    \tilde{r}^{(m)}_i
    &=
    \frac{r^{(m)}_i}{\sqrt{\frac{1}{T}\sum_{k=1}^{T}\big(r^{(m)}_k\big)^2}+\varepsilon}.
\end{aligned}
\label{eq:module-conflict}
\end{equation}
We map $\tilde{r}^{(m)}_i$ to a soft modular gradient gate
$\alpha^{(m)}_i\in[\alpha_{\min},1]$ with temperature $\tau_{\mathrm{gate}}>0$
and floor $\alpha_{\min}\in[0,1]$:
\begin{equation}
    \alpha^{(m)}_i
    =
    \begin{cases}
        1, & \tilde{r}^{(m)}_i\geq 0,\\[3pt]
        \max\!\left(\alpha_{\min},\,\exp\!\big(\tilde{r}^{(m)}_i/\tau_{\mathrm{gate}}\big)\right), & \tilde{r}^{(m)}_i<0.
    \end{cases}
    \label{eq:module-selection}
\end{equation}

To preserve task-specific capacity when trunk updates are throttled, linear
layers in each adapted module $m\in\mathcal{M}$ add a task-routed rank-$r$ LoRA
branch $\Delta W_m^{(i)}=s\,U_m^{(i)}V_m^{(i)}$ to their shared weights $W_m$:
\begin{equation}
    W_m^{(i)}
    =
    W_m+\Delta W_m^{(i)},
    \qquad
    \Delta W_m^{(i)}=s\,U_m^{(i)}V_m^{(i)}.
    \label{eq:routed-lora}
\end{equation}
During backpropagation on a task-$i$ batch (\cref{fig:adaptive-sampling}c, left),
shared-trunk gradients in module $m$ are scaled via
$g^{\mathrm{trunk},m}_i\leftarrow\alpha^{(m)}_i g^{\mathrm{trunk},m}_i$, while
the private adapter $(U_m^{(i)},V_m^{(i)})$ receives the unattenuated gradient
$g^{\mathrm{LoRA},m}_i$. Independent module gates
(\cref{fig:adaptive-sampling}c, right) damp only clashing module--task pairs
(\eg, $\alpha^{(\text{Lang})}_{\text{Turn}}=0.54$,
$\alpha^{(\text{Heads})}_{\text{Sweep}}=0.62$) while keeping cooperative
modules fully open ($\alpha^{(m)}_i=1.00$; closed-loop trajectories and
overhead in \cref{app:schedule-dynamics,app:efficiency}). \cref{alg:suga}
summarizes the full training loop. In practice, forward control and backward
gating run online out of the box (with all-module LoRA by default); when
minimizing adapter footprint, one can first run LoRA-free SuGA and use its
logged conflict profile (\cref{fig:gradient-alignment}c,
\cref{fig:cross-benchmark-conflict}) to attach routed LoRA only to conflicted
modules in the next run---a modest cost at post-training scale
(\cref{app:econ-ablation}).


\begin{figure*}[t]
    \centering
    \includegraphics[width=\textwidth]{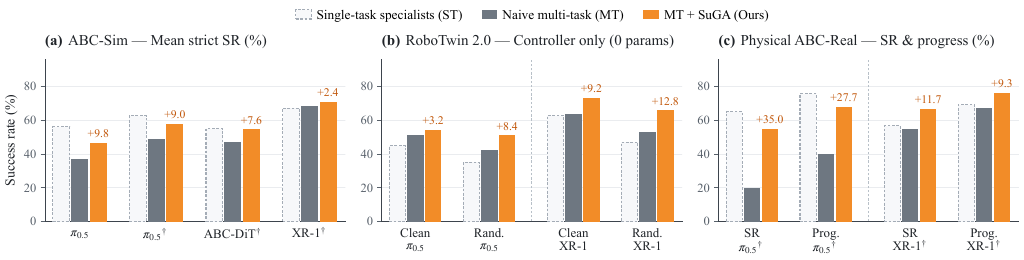}
    \caption{\textbf{Cross-backbone and cross-benchmark summary of mean performance} across \cref{tab:abc-sim-main,tab:robotwin-main,tab:abc-real-main}, comparing task specialists (\emph{ST}), naive multi-task (\emph{MT}), and \emph{MT+SuGA} (full adaptation on ABC-Sim and ABC-Real; controller-only with $0$ added parameters on RoboTwin~2.0; orange labels denote point gains over \emph{MT}).
    \textbf{(a)~ABC-Sim} (\cref{tab:abc-sim-main}, mean strict SR): SuGA recovers $51\%$--$95\%$ of the \emph{ST}--\emph{MT} deficit on conflicted backbones ($\pi_{0.5}$, $\pi_{0.5}^{\dagger}$, ABC-DiT$^{\dagger}$) and surpasses both \emph{ST} and \emph{MT} on XR-1$^{\dagger}$ ($70.8\%$).
    \textbf{(b)~RoboTwin~2.0} (\cref{tab:robotwin-main}, clean and domain-randomized SR): SuGA's joint task--flow controller alone yields substantial gains over \emph{MT} on both $\pi_{0.5}$ ($+3.2$/$+8.4$) and XR-1 ($+9.2$/$+12.8$).
    \textbf{(c)~Physical ABC-Real} (\cref{tab:abc-real-main}, strict SR and progress): SuGA recovers $+35.0$ SR ($+27.7$ progress) over \emph{MT} on $\pi_{0.5}^{\dagger}$ and surpasses \emph{ST} by $+10.0$ SR ($+11.7$ over \emph{MT}) on XR-1$^{\dagger}$.}
    \label{fig:cross-backbone-summary}
\end{figure*}

\section{Experiments}
\label{sec:experiments}

To test how SuGA's forward scheduling and backward modular surgery behave
across cooperative, locally conflicted, and multi-module conflict regimes, we
evaluate simulated (ABC-Sim~\cite{allshire2026abc},
RoboTwin~2.0~\cite{chen2026robotwin}) and physical
(ABC-Real~\cite{allshire2026abc}) bimanual manipulation across three pretrained
foundation policy families from 2B to 5B parameters: 3.6B
$\pi_{0.5}$~\cite{black2025pi05}, 2.0B ABC-DiT~\cite{allshire2026abc}, and
5.1B XR-1~\cite{xiaomi2026robotics1} (\cref{fig:cross-backbone-summary}).
In every setting, \emph{ST} trains one specialist per task, while \emph{MT}
and \emph{MT+SuGA} fine-tune the \emph{same} checkpoint on the pooled multi-task
dataset under a uniform task prior ($p_0(i)=1/T$) and matched batch sizes,
optimizer schedules, step budgets, and training-time Real-Time Chunking (RTC,
denoted ${}^{\dagger}$)~\cite{black2025rtc,black2026rtc-train} settings
(probing disjoint held-out episodes every $K=2000$ steps across $B=8$ quantile
bins with $\delta_j=0$; full controller and adapter recipes in
\cref{app:training-hyperparams}).
Our experiments are designed to answer five key questions:
\begin{itemize}
    \item \textbf{Q1 (\cref{sec:abc-sim}):} Can SuGA resolve destructive
    multi-task conflict across VLA and DiT backbones while still improving
    strong low-conflict priors?
    \item \textbf{Q2 (\cref{sec:abc-sim-ablations}):} Why must joint task--flow
    scheduling and online module-wise trunk gating be coupled rather than
    applied in isolation?
    \item \textbf{Q3 (\cref{sec:robotwin}):} When motor gradients align under
    heavy visual randomization, can SuGA's forward controller alone surpass
    specialists with zero added parameters?
    \item \textbf{Q4 (\cref{sec:abc-real}):} Does SuGA overcome physical
    multi-module conflict under cross-station optical and contact gaps, even
    on 5B backbones?
    \item \textbf{Q5 (\cref{sec:summary-diagnostics}; \cref{app:analysis}):} Do SuGA's
    diagnostics prescribe minimal surgical interventions across post-training
    regimes at low parameter and wall-time cost?
\end{itemize}

\begin{table}[t]
    \centering
    \small
    \sugatabstyle
    \setlength{\tabcolsep}{2.6pt}
    \caption{\textbf{ABC-Sim multi-task post-training across policy backbones}
    (strict success, \%, ${}^{\dagger}$RTC; Btl.: Bottles, Swp.: Sweep, Turn:
    Turn mug, Plt.: Plates, Hang: Hang mug). SuGA recovers $51\%$--$95\%$ of
    the \emph{ST}--\emph{MT} deficit on conflicted backbones ($\pi_{0.5}$,
    $\pi_{0.5}^{\dagger}$, ABC-DiT$^{\dagger}$) and surpasses both \emph{ST}
    and \emph{MT} on XR-1$^{\dagger}$ ($\mathbf{70.8\%}$). Full results
    including conflict-diagnosed economical (\emph{Econ.}) adapter scopes
    appear in \cref{tab:abc-sim-full} (\cref{app:econ-ablation}).}
    \label{tab:abc-sim-main}
    \begin{tabular}{@{}llrrrrrr@{}}
        \toprule
        Policy                                  & Method  & Btl.        & Swp.        & Turn        & Plt.        & Hang        & Avg.\\
        \midrule
        \rowcolor{refrow} $\pi_{0.5}$           & ST      & 88          & 52          & 34          & 76          & 31          & 56.2\\
        $\pi_{0.5}$                             & MT      & 76          & 2           & 36          & 41          & 30          & 37.0\\
        $\pi_{0.5}$                             & MT+SuGA & \textbf{91} & \textbf{4}  & \textbf{53} & \textbf{52} & \textbf{34} & \textbf{46.8}\\
        \midrule
        \rowcolor{refrow} $\pi_{0.5}^{\dagger}$ & ST      & 86          & 55          & 50          & 83          & 40          & 62.8\\
        $\pi_{0.5}^{\dagger}$                   & MT      & \textbf{91} & 2           & 54          & 57          & \textbf{41} & 49.0\\
        $\pi_{0.5}^{\dagger}$                   & MT+SuGA & 90          & \textbf{35} & \textbf{64} & \textbf{69} & 32          & \textbf{58.0}\\
        \midrule
        \rowcolor{refrow} ABC-DiT$^{\dagger}$   & MT-All  & 91          & 5           & 50          & 74          & 39          & 51.8\\
        \rowcolor{refrow} ABC-DiT$^{\dagger}$   & ST      & 90          & 15          & 55          & 75          & 40          & 55.0\\
        ABC-DiT$^{\dagger}$                     & MT      & 80          & 0           & 50          & 65          & \textbf{40} & 47.0\\
        ABC-DiT$^{\dagger}$                     & MT+SuGA & \textbf{90} & \textbf{20} & \textbf{55} & \textbf{70} & 38          & \textbf{54.6}\\
        \midrule
        \rowcolor{refrow} XR-1$^{\dagger}$      & ST      & 96          & 80          & 38          & 80          & 42          & 67.2\\
        XR-1$^{\dagger}$                        & MT      & 94          & 70          & 48          & \textbf{84} & \textbf{46} & 68.4\\
        XR-1$^{\dagger}$                        & MT+SuGA & \textbf{96} & \textbf{76} & \textbf{68} & 72          & 42          & \textbf{70.8}\\
        \bottomrule
    \end{tabular}
\end{table}

\subsection{ABC-Sim: Conflict Recovery~(Q1)}
\label{sec:abc-sim}

\paragraph{Setup.}
We evaluate five bimanual manipulation skills in
ABC-Sim~\cite{allshire2026abc} (\emph{Bottles}, \emph{Sweep}, \emph{Turn mug},
\emph{Plates}, and \emph{Hang mug}) across 100 fixed-seed worlds per task.
Our comparison covers $\pi_{0.5}$~\cite{black2025pi05} without and with RTC
($\pi_{0.5}^{\dagger}$; 20k \emph{ST}, 40k \emph{MT}/\emph{MT+SuGA} steps),
ABC-DiT$^{\dagger}$~\cite{allshire2026abc} alongside its 200k-step 20-task
parent (\emph{MT-All}; 25k \emph{ST}, 40k \emph{MT}/\emph{MT+SuGA}), and
dual-head XR-1$^{\dagger}$~\cite{xiaomi2026robotics1} (30k \emph{ST}, 50k
\emph{MT}/\emph{MT+SuGA}). Here \emph{MT+SuGA} pairs the joint task--flow
controller with all-module gating and routed LoRA. Conflict-diagnosed
economical (\emph{Econ.}) scopes are analyzed in
\cref{sec:summary-diagnostics} and \cref{app:econ-ablation} (\cref{tab:abc-sim-full}).

\paragraph{Q1a: Resolving negative transfer on conflicted backbones.}
When cross-task gradients clash, naive \emph{MT} collapses precision skills
while SuGA recovers \textbf{51\%--95\%} of the specialist deficit
(\cref{tab:abc-sim-main}). On $\pi_{0.5}$, naive \emph{MT} drops 19.2 points
below \emph{ST} (37.0\% vs.\ 56.2\%), whereas \emph{MT+SuGA} improves every
task to reach \textbf{46.8\%} (51\% recovery) and beats \emph{ST} on three of
five skills. Under RTC ($\pi_{0.5}^{\dagger}$), \emph{MT+SuGA} rescues
\emph{Sweep} ($2\%\!\to\!35\%$), lifts \emph{Plates} ($57\%\!\to\!69\%$) and
\emph{Turn mug} ($54\%\!\to\!64\%$), and reaches \textbf{58.0\%} (65\% recovery).
On ABC-DiT$^{\dagger}$, five-task \emph{MT} falls below its 20-task
\emph{MT-All} parent ($51.8\%\!\to\!47.0\%$), whereas \emph{MT+SuGA} reaches
\textbf{54.6\%} (\textbf{95\%} recovery), restores \emph{Bottles} to 90\%, and
lifts \emph{Sweep} from 0\% to 20\% (above \emph{ST} at 15\%).

\paragraph{Q1b: Refining strong in-domain broad priors.}
On XR-1$^{\dagger}$, 5B multi-embodiment pretraining provides a broad in-domain
prior with minimal conflict (\cref{sec:summary-diagnostics}; \cref{app:conflict-diagnostics}),
so naive \emph{MT} edges past \emph{ST} (68.4\% vs.\ 67.2\%). Even here,
\emph{MT+SuGA} preserves shared transfer while adding task-specific refinement:
it raises mean success to \textbf{70.8\%} and pushes \emph{Turn mug}
\textbf{+30 points} beyond dedicated \emph{ST} ($38\%\!\to\!68\%$).

\subsection{Ablations: Forward \& Backward Surgery~(Q2)}
\label{sec:abc-sim-ablations}

We isolate SuGA's forward and backward mechanisms on ABC-Sim ($\pi_{0.5}$)
under matched batch sizes (256), step budgets, and 100-world seeded rollouts.

\begin{table}[t]
    \centering
    \small
    \sugatabstyle
    \setlength{\tabcolsep}{3.8pt}
    \caption{\textbf{Forward task--flow surgery ablation on ABC-Sim} ($\pi_{0.5}$
    strict success, \%, routed LoRA and modular gating active, ${}^{\dagger}$RTC).
    Adapting flow noise alone (\emph{Flow only}) fails to improve over baseline
    sampling (\emph{Off}), whereas \emph{Task--flow joint} control consistently
    outperforms both \emph{Off} and \emph{Task only} control.}
    \label{tab:abc-sim-controller-ablation}
    \begin{tabular}{@{}lrrrrrr@{}}
        \toprule
        Controller & Btl. & Swp. & Turn & Plt. & Hang & Avg.\\
        \midrule
        Off ($q_0$) & 68 & 1 & 30 & 47 & \textbf{38} & 36.8\\
        Flow only & 62 & \textbf{6} & 35 & 46 & 36 & 37.0\\
        Task only & 88 & 3 & 43 & \textbf{58} & 36 & 45.6\\
        Task--flow joint & \textbf{91} & 4 & \textbf{53} & 52 & 34 & \textbf{46.8}\\
        \midrule
        Task only$^{\dagger}$ & 78 & 18 & 59 & 60 & \textbf{39} & 50.8\\
        Task--flow joint$^{\dagger}$ & \textbf{90} & \textbf{35} & \textbf{64} & \textbf{69} & 32 & \textbf{58.0}\\
        \bottomrule
    \end{tabular}
\end{table}

\paragraph{Q2a: Why joint task--flow scheduling beats marginal control.}
Backward surgery alone cannot compensate for uniform input sampling, and task
probabilities must be scheduled \emph{jointly} with flow noise
(\cref{tab:abc-sim-controller-ablation}). Holding all-module gating and routed
LoRA fixed, baseline sampling (\emph{Off}, 36.8\%) fails to improve over naive
\emph{MT} (37.0\%), while adapting a shared flow marginal (\emph{Flow only},
37.0\%) cancels opposing low- vs.\ high-noise task preferences. Reweighting
tasks alone (\emph{Task only}, 45.6\%) captures coarse task affinity, whereas
\emph{Task--flow joint} adds +1.2 points without RTC (+10.0 over \emph{Off}) and
\textbf{+7.2 points} under RTC ($50.8\%\!\to\!58.0\%$), lifting \emph{Sweep}
from 18\% to 35\% and \emph{Bottles} from 78\% to 90\% (bin mechanism in
\cref{app:schedule-dynamics}, \cref{fig:flow-time-schedule}).

\begin{table}[t]
    \centering
    \small
    \sugatabstyle
    \setlength{\tabcolsep}{2.5pt}
    \caption{\textbf{Backward modular surgery ablation on ABC-Sim} ($\pi_{0.5}$
    strict success, \%, joint controller fixed). Routed LoRA without trunk
    gating barely improves over a purely shared trunk, whereas online
    \emph{Modular} gating across all modules beats both static module subsets
    and a single \emph{Global} gate.}
    \label{tab:abc-sim-lora-ablation}
    \begin{tabular}{@{}llrrrrrr@{}}
        \toprule
        Routed LoRA & Gate & Btl. & Swp. & Turn & Plt. & Hang & Avg.\\
        \midrule
        None & None & 80 & 0 & 31 & \textbf{58} & \textbf{35} & 40.8\\
        \midrule
        VLM & Modular & 77 & 1 & 41 & 53 & 30 & 40.4\\
        VLM+Expert & Modular & 85 & 3 & 33 & 50 & \textbf{35} & 41.2\\
        \midrule
        All modules & None & 81 & 4 & 34 & 56 & 31 & 41.2\\
        All modules & Global & 87 & \textbf{5} & 45 & 57 & 28 & 44.4\\
        All modules & Modular & \textbf{91} & 4 & \textbf{53} & 52 & 34 & \textbf{46.8}\\
        \bottomrule
    \end{tabular}
\end{table}

\paragraph{Q2b: Why routed LoRA requires online module-wise gating.}
Conversely, scheduling alone leaves residual module clashes unresolved, and
routed LoRA helps only when paired with online per-module trunk gates
(\cref{tab:abc-sim-lora-ablation}). With the joint controller fixed, a purely
shared trunk (\emph{None}\,/\,\emph{None}, 40.8\%) gains +3.8 points over naive
\emph{MT} with zero added parameters, whereas un-gated routed LoRA (\emph{All
modules}\,/\,\emph{None}, 41.2\%) barely improves because conflicting gradients
still corrupt $W_m$. A single \emph{Global} gate reaches 44.4\%, and independent \emph{Modular}
gates reach \textbf{46.8\%} (+6.0 over \emph{None}\,/\,\emph{None}), matching
the global masking in \cref{fig:gradient-alignment}c. Restricting adaptation to
static module subsets (\emph{VLM} at 40.4\%, adapting vision+language;
\emph{VLM+Expert} at 41.2\%) likewise falls short when conflict also hits
action/time heads and shifts across modules over training.

\begin{figure*}[t]
    \centering
    \includegraphics[width=\textwidth]{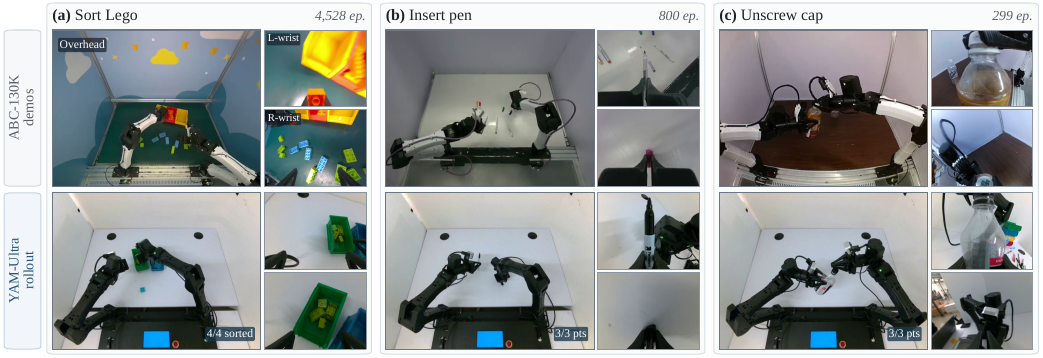}
    \caption{\textbf{Physical bimanual manipulation tasks and closed-loop YAM-Ultra rollouts on ABC-Real.}
    Synchronized overhead and dual wrist-camera views comparing crowd-sourced ABC-130K training stations (\textbf{top}) against standardized I2RT YAM-Ultra closed-loop \emph{MT+SuGA} rollouts (\textbf{bottom}) across \textbf{(a)}~\emph{Lego} (4,528 ep.; $4/4$ sorted), \textbf{(b)}~\emph{Pens} (800 ep.; $3/3$ progress pts), and \textbf{(c)}~\emph{Caps} (299 ep.; $3/3$ progress pts). Full four-stage chronological rollout sequences appear in \cref{fig:abc-real-rollouts} (\cref{app:abc-real-rollouts}).}
    \label{fig:abc-real-tasks}
\end{figure*}

\subsection{RoboTwin 2.0: Zero-Parameter Synergy~(Q3)}
\label{sec:robotwin}

\begin{table}[t]
    \centering
    \footnotesize
    \sugatabstyle
    \setlength{\tabcolsep}{2.3pt}
    \caption{\textbf{RoboTwin~2.0 under visual domain randomization}
    (\textbf{Clean\,$|$\,Rand.\ SR}, \%; HM: hanging mug, MSP: move stapler
    pad, SB3: stack bowls, TS: turn switch, PCB: place can basket). With
    $0$ added parameters (controller-only, no routed LoRA or gating), SuGA
    substantially outperforms both \emph{ST} and \emph{MT} across
    $\pi_{0.5}$ and XR-1.}
    \label{tab:robotwin-main}
    \begin{tabular}{@{}llcccccc@{}}
        \toprule
                                      &         & \multicolumn{6}{c}{\textbf{Clean\;$|$\;Rand.\ SR} (\%)} \\
        \cmidrule(lr){3-8}
        Policy                        & Method  & HM                               & MSP                              & SB3                              & TS                               & PCB                              & Avg.\\[-2pt]
                                      &         &                                  &                                  &                                  &                                  &                                  & {\scriptsize (C$|$R)}\\
        \midrule
        \rowcolor{refrow} $\pi_{0.5}$ & MT-All  & \cpair{18}{17}                   & \cpair{56}{42}                   & \cpair{77}{71}                   & \cpair{62}{54}                   & \cpair{62}{62}                   & \cpairavg{55.0}{49.2}\\
        \rowcolor{refrow} $\pi_{0.5}$ & ST      & \cpair{44}{25}                   & \cpair{22}{5}                    & \cpair{75}{65}                   & \cpair{24}{25}                   & \cpair{59}{55}                   & \cpairavg{44.8}{35.0}\\
        $\pi_{0.5}$                   & MT      & \cpair{\textbf{55}}{\textbf{50}} & \cpair{24}{20}                   & \cpair{76}{77}                   & \cpair{48}{38}                   & \cpair{53}{28}                   & \cpairavg{51.2}{42.6}\\
        $\pi_{0.5}$                   & MT+SuGA & \cpair{23}{22}                   & \cpair{\textbf{44}}{\textbf{45}} & \cpair{\textbf{81}}{\textbf{78}} & \cpair{\textbf{64}}{\textbf{55}} & \cpair{\textbf{60}}{\textbf{55}} & \cpairavg{\textbf{54.4}}{\textbf{51.0}}\\
        \midrule
        \rowcolor{refrow} XR-1        & ST      & \cpair{55}{18}                   & \cpair{60}{55}                   & \cpair{81}{54}                   & \cpair{59}{53}                   & \cpair{59}{55}                   & \cpairavg{62.8}{47.0}\\
        XR-1                          & MT      & \cpair{45}{\textbf{23}}          & \cpair{74}{73}                   & \cpair{\textbf{86}}{70}          & \cpair{82}{62}                   & \cpair{33}{37}                   & \cpairavg{64.0}{53.0}\\
        XR-1                          & MT+SuGA & \cpair{\textbf{52}}{15}          & \cpair{\textbf{82}}{\textbf{88}} & \cpair{78}{\textbf{77}}          & \cpair{\textbf{92}}{\textbf{84}} & \cpair{\textbf{62}}{\textbf{65}} & \cpairavg{\textbf{73.2}}{\textbf{65.8}}\\
        \bottomrule
    \end{tabular}
\end{table}

\paragraph{Setup.}
To test generalization to a new embodiment (Aloha-AgileX), heavy visual domain
randomization, and an in-domain synergy regime, we evaluate five bimanual tasks
in RoboTwin~2.0~\cite{chen2026robotwin} (\emph{HM}, \emph{MSP}, \emph{SB3},
\emph{TS}, and \emph{PCB}) on $\pi_{0.5}$ (relative EEF pose) and 5B XR-1
(joint EEF-plus-joint prediction). Unlike the released 50-task $\pi_{0.5}$
parent (\emph{MT-All}, 50 clean demos/task), \emph{ST}, \emph{MT}, and
\emph{MT+SuGA} post-train on 50 clean plus 500 domain-randomized demos per task
and evaluate on the official \emph{clean} and \emph{randomized} splits. Because
per-task demos underfit visual randomization while shared trunk modules stay
cooperative across all five tasks ($0\%$ conflict in \emph{Flow expert} on
$\pi_{0.5}$ and $\le 3\%$ across all modules on XR-1;
\cref{sec:summary-diagnostics}; \cref{fig:cross-benchmark-conflict}c,d,
\cref{app:conflict-diagnostics}), \emph{MT+SuGA} runs \emph{only} the forward
joint task--flow controller with \textbf{zero} LoRA parameters and no trunk
gating.

\paragraph{Q3: Harvesting cross-task synergy with zero added parameters.}
When per-task data underfits visual variation and motor gradients align, SuGA's
forward controller substantially outperforms both \emph{ST} and \emph{MT}
without adding a single parameter (\cref{tab:robotwin-main}). Even with 550
trajectories per task, isolated specialists underfit wide visual shifts
(\emph{ST}: 44.8\%/35.0\% on $\pi_{0.5}$, 22\%/5\% on \emph{MSP}; 62.8\%/47.0\%
on XR-1). Pooling all five tasks helps (\emph{MT}: 51.2\%/42.6\% on $\pi_{0.5}$;
64.0\%/53.0\% on XR-1), yet uniform task--time sampling leaves major transfer
unrealized and regresses \emph{PCB} ($55\%\!\to\!28\%$ and $55\%\!\to\!37\%$).
At identical model capacity, \emph{MT+SuGA} improves randomized success on four
of five skills (trading off on \emph{HM}). It lifts $\pi_{0.5}$ overall to
\textbf{54.4\%}/\textbf{51.0\%} (+3.2/\textbf{+8.4} over \emph{MT}, +9.6/+16.0
over \emph{ST}, and +1.8 randomized points above 50-task \emph{MT-All}) and
XR-1 to \textbf{73.2\%}/\textbf{65.8\%} (\textbf{+9.2}/\textbf{+12.8}
over \emph{MT}, +10.4/+18.8 over \emph{ST}, with +28 randomized points on
\emph{PCB} and +22 on \emph{TS}).

\subsection{ABC-Real: Physical Deployment~(Q4)}
\label{sec:abc-real}

\begin{table}[t]
    \centering
    \small
    \sugatabstyle
    \setlength{\tabcolsep}{4.3pt}
    \caption{\textbf{Physical bimanual manipulation on ABC-Real}
    (\textbf{SR\,$|$\,Prog.}, \%: strict success vs.\ normalized progress
    score over 20 trials/task on YAM-Ultra, ${}^{\dagger}$RTC). Starting from a
    uniform task prior ($p_0(i)=1/3$) despite $15\times$ episode imbalance,
    SuGA resolves physical cross-task conflict across both backbones and
    surpasses dedicated \emph{ST} specialists across \emph{all three} physical
    tasks on XR-1$^{\dagger}$.}
    \label{tab:abc-real-main}
    \begin{tabular}{@{}llcccc@{}}
        \toprule
                                                &         & \multicolumn{4}{c}{\textbf{SR\;$|$\;Prog.} (\%)} \\
        \cmidrule(lr){3-6}
        Policy                                  & Method  & Lego                             & Pens                             & Caps                             & Avg.\\[-2pt]
                                                &         & {\scriptsize (4,528 ep.)}        & {\scriptsize (800 ep.)}          & {\scriptsize (299 ep.)}          & {\scriptsize (SR$|$Prog.)}\\
        \midrule
        \rowcolor{refrow} $\pi_{0.5}^{\dagger}$ & ST      & \spair{80}{95}                   & \spair{20}{35}                   & \spair{95}{97}                   & \spairavg{65.0}{75.7}\\
        $\pi_{0.5}^{\dagger}$                   & MT      & \spair{60}{86}                   & \spair{0}{8}                     & \spair{0}{26}                    & \spairavg{20.0}{40.0}\\
        $\pi_{0.5}^{\dagger}$                   & MT+SuGA & \spair{\textbf{85}}{\textbf{92}} & \spair{\textbf{30}}{\textbf{44}} & \spair{\textbf{50}}{\textbf{67}} & \spairavg{\textbf{55.0}}{\textbf{67.7}}\\
        \midrule
        \rowcolor{refrow} XR-1$^{\dagger}$      & ST      & \spair{90}{98}                   & \spair{0}{25}                    & \spair{80}{85}                   & \spairavg{56.7}{69.3}\\
        XR-1$^{\dagger}$                        & MT      & \spair{80}{95}                   & \spair{\textbf{15}}{33}          & \spair{70}{73}                   & \spairavg{55.0}{67.0}\\
        XR-1$^{\dagger}$                        & MT+SuGA & \spair{\textbf{95}}{\textbf{99}} & \spair{\textbf{15}}{\textbf{37}} & \spair{\textbf{90}}{\textbf{93}} & \spairavg{\textbf{66.7}}{\textbf{76.3}}\\
        \bottomrule
    \end{tabular}
\end{table}

\paragraph{Workstation setup and scoring rubrics.}
We evaluate physical bimanual manipulation on an I2RT YAM-Ultra
workstation~\cite{i2rt2025yam,allshire2026abc} across three ABC-130K tasks that
combine coarse planar sorting with millimeter-tolerance bimanual coordination
(\cref{fig:abc-real-tasks}; chronological rollout sequences in
\cref{app:abc-real-rollouts}, \cref{fig:abc-real-rollouts}):
\textbf{(a)~Sort Lego bricks} (\emph{Lego}, 4,528 ep.; prompt
\emph{``sort the legos into containers by color''} over two green and two blue
bricks before pre-populated bins; $4$ progress points: $+1$/brick, $4/4$ strict
success);
\textbf{(b)~Insert pen into cap} (\emph{Pens}, 800 ep.; prompt
\emph{``insert the pens into the pen caps''} over a centrally placed black
marker and cap; $3$ progress points: $+1$ bimanual lift of both pieces, $+2$
mid-air insertion, $3/3$ strict success); and
\textbf{(c)~Unscrew bottle cap} (\emph{Caps}, 299 ep.; prompt
\emph{``unscrew the bottle caps''} over an upright plastic bottle; $3$ progress
points: $+1$ bimanual stabilization, $+2$ rotary unscrewing and detachment,
$3/3$ strict success).
Unlike crowd-sourced ABC-130K collection stations (\cref{fig:abc-real-tasks},
top), our evaluation workstation (\cref{fig:abc-real-tasks}, bottom;
\cref{fig:abc-real-rollouts}) uses a standardized white enclosure. To bridge
cross-station calibration shifts, all policies use forward-kinematics
retargeting to relative EEF chunks ($\pi_{0.5}^{\dagger}$) or EEF-plus-joint
targets (XR-1$^{\dagger}$), proprioceptive dropout, and 30\,Hz closed-loop IK
with RTC (\cref{app:training-hyperparams}). Each checkpoint is evaluated over
20 matched physical trials per task, and we report both strict success
(\emph{SR}) and normalized multi-stage progress (\emph{Prog.}).

\paragraph{Q4: Overcoming physical multi-module conflict across backbones.}
Combining coarse sorting with millimeter-tolerance manipulation under physical
optics and contact gaps triggers severe multi-module conflict across both
backbones, whereas SuGA matches or surpasses dedicated specialists in a single
policy (\cref{tab:abc-real-main}). On $\pi_{0.5}^{\dagger}$, \emph{ST} reaches
65.0\% SR (75.7\% progress), whereas naive \emph{MT} collapses to 20.0\% SR
(40.0\% progress). Perceptual and language conflicts cause \emph{MT} to drop
\emph{Lego} bricks into the wrong color bin (60\% SR, 86\% progress), while
cross-task interference and $15\times$ episode imbalance stall multi-turn wrist
rotation after stabilizing \emph{Caps} bottles (0\% SR, 26\% progress) and
break initial pickup on \emph{Pens} (0\% SR, 8\% progress). \emph{MT+SuGA} restores
strict success to \textbf{55.0\%} (\textbf{+35.0 points}, 67.7\% progress, 78\%
gap recovery): it eliminates semantic color confusion on \emph{Lego} (85\% vs.\
80\% \emph{ST}), beats \emph{ST} on mid-air \emph{Pens} (30\% vs.\ 20\%), and
rescues rotary \emph{Caps} unscrewing from 0\% to 50\%.

Even 5B XR-1$^{\dagger}$, whose broad prior suppresses conflict in simulation,
suffers multi-module physical conflict
(\cref{sec:summary-diagnostics}; \cref{app:conflict-diagnostics}). Pooled \emph{MT}
unlocks mid-air \emph{Pens} ($0\%\!\to\!15\%$ SR) yet degrades \emph{Lego}
($90\%\!\to\!80\%$) and \emph{Caps} ($80\%\!\to\!70\%$) by 10 points each,
falling below \emph{ST} overall (55.0\% vs.\ 56.7\% SR). \emph{MT+SuGA} retains
the \emph{Pens} transfer while reversing both regressions: it reaches
\textbf{66.7\%} SR and \textbf{76.3\%} progress (+11.7 SR over \emph{MT}, +10.0
over \emph{ST}) and surpasses dedicated specialists across \emph{all three}
physical tasks (95\%, 15\%, and 90\%).

\subsection{Diagnostics, Regimes, and Efficiency~(Q5)}
\label{sec:summary-diagnostics}

We distill SuGA's closed-loop dynamics, post-training regime prescriptions, and
computational efficiency below, with full analyses in \cref{app:analysis}.

\paragraph{Q5a: Self-modulating curricula and trunk gates (\cref{app:schedule-dynamics}).}
On ABC-Sim, donor skills (\emph{Turn mug}, \emph{Hang mug}) yield positive
utility $\phi_{\mu^\star}(i,b)$ only at high noise ($b_6$--$b_8$) while precision
recipients (\emph{Bottles}, \emph{Sweep}) favor low-noise bins ($b_1$--$b_3$). A
shared \emph{Flow only} marginal cancels these opposing signs toward $r_0(t)$,
whereas joint scheduling $\pi^\star(t\mid i)$ achieves $2.09\times$--$2.38\times$
higher predicted alignment gain than \emph{Task only}
(\cref{fig:flow-time-schedule}). Both $D_{\mathrm{KL}}(q^\star\Vert q_0)$ and
trunk gates $\alpha^{(m)}_i$ self-modulate over training: gates damp
mid-training perceptual drift on conflicted $\pi_{0.5}^{\dagger}$
($\bar{\alpha}_{\mathrm{vis}}=0.73$), whereas on low-conflict ABC-Sim
XR-1$^{\dagger}$ the curriculum stays near-uniform ($D_{\mathrm{KL}}\le 0.005$)
and gates remain open ($\alpha^{(m)}_i=1.00$ on three of four modules;
\cref{fig:temporal-evolution}).

\paragraph{Q5b: Three regimes and economical scopes (\cref{app:conflict-diagnostics,app:econ-ablation}).}
Schedule-integrated module alignment
(\cref{fig:cross-benchmark-conflict}) separates three post-training regimes and
prescribes minimal surgery for each (\cref{tab:abc-sim-full}).
\textbf{(1)~In-domain synergy} (\emph{RoboTwin~2.0} on $\pi_{0.5}$, XR-1;
\cref{fig:cross-benchmark-conflict}c,d): shared modules align ($0\%$ conflict in
\emph{Flow expert} on $\pi_{0.5}$, $\le 3\%$ across all modules on XR-1) while
per-task data underfits visual shifts, so the \emph{forward controller alone}
($0\%$ added parameters) lifts randomized SR by $+8.4$ and $+12.8$ points.
\textbf{(2)~In-domain broad prior} (\emph{ABC-Sim} on ABC-DiT$^{\dagger}$,
XR-1$^{\dagger}$): conflict stays localized to \emph{Vision}/\emph{Conditioning}
($45\%$--$50\%$ on ABC-DiT$^{\dagger}$, $\le 8\%$ in \emph{DiT Trunk}) or
minimal ($\le 13\%$ on XR-1$^{\dagger}$), so targeted \emph{Vision+Cond.\
(Econ.)} LoRA ($+0.15\%$ vs.\ $+1.17\%$ active params) recovers $93\%$ of the
specialist gap on ABC-DiT$^{\dagger}$ ($54.4\%$ vs.\ $54.6\%$ all-module SuGA),
while controller-only SuGA ($0$ LoRA params, $67.6\%$) tracks \emph{MT} on
XR-1$^{\dagger}$ ($68.4\%$) and all-module adaptation reaches $70.8\%$.
\textbf{(3)~Natural task conflict and prior domain gap} (\emph{ABC-Sim}
$\pi_{0.5}$/$\pi_{0.5}^{\dagger}$ and physical \emph{ABC-Real}
$\pi_{0.5}^{\dagger}$/XR-1$^{\dagger}$): incompatible precision demands and
prior domain gap induce \emph{multi-module conflict} ($37\%$--$58\%$, masked
globally), where \emph{full SuGA} outperforms partial \emph{VLM (Econ.)}
($58.0\%$ vs.\ $53.6\%$ on $\pi_{0.5}^{\dagger}$) and rescues physical
deployment ($+35.0$ and $+11.7$ SR points).

\paragraph{Q5c: Parameter, storage, and probe efficiency (\cref{app:efficiency}).}
SuGA adds $0\%$--$4.18\%$ active parameters per forward pass and stores one
consolidated checkpoint \textbf{$4.11\times$--$5.00\times$} smaller than
$5\times\text{\emph{ST}}$ specialists (\cref{tab:compute-overhead}). Sharding
additive probe micro-steps across GPUs and caching vision/VLM prefixes across
$B=8$ bins keeps probing ($K=2000$) to \textbf{$0.9\%$--$1.0\%$} of wall-time
on $\pi_{0.5}^{\dagger}$/ABC-DiT$^{\dagger}$ and \textbf{$5.4\%$--$5.8\%$} on
video-decoded XR-1$^{\dagger}$, with \textbf{zero} deployment latency overhead
(\cref{tab:training-speed-overhead}).


\section{Conclusion}
\label{sec:conclusion}

Multi-task post-training of robotic foundation models is governed by
cross-task gradient interactions that reverse sign across flow-noise levels,
localize to specific modules while remaining masked globally, and escalate
across modules when natural task conflict meets domain gap from pretraining
priors. We introduced \textbf{SuGA} (\textbf{Su}rgical \textbf{G}radient
\textbf{A}lignment), coupling a constrained joint task--flow curriculum
controller on the forward pass with online module-wise trunk gating and
task-routed LoRA on the backward pass at zero inference latency overhead. Across
$\pi_{0.5}$, ABC-DiT, and 5B XR-1 on ABC-Sim, RoboTwin~2.0, and physical
ABC-Real workstations, SuGA amplifies in-domain synergy with zero added
parameters, prescribes compact module-targeted adapters under broad priors, and
resolves severe multi-module conflict to match or surpass single-task
specialists in one consolidated policy.

\paragraph{Limitations.}
While sharded probing adds only $1\%$--$6\%$ wall-time overhead at $T=5$ tasks
(\cref{app:efficiency}, \cref{tab:training-speed-overhead}), refresh cost scales
linearly with $TB$ task--flow cells, making exhaustive probing expensive across
dozens of skills. Approximating cell alignment via low-dimensional random
gradient projections or bandit-style subset probing is a promising direction
for scaling SuGA to large skill libraries.


\FloatBarrier

{
    \small
    \bibliographystyle{ieeenat_fullname}
    \bibliography{main}

\begin{thebibliography}{69}
\providecommand{\natexlab}[1]{#1}
\providecommand{\url}[1]{\texttt{#1}}
\expandafter\ifx\csname urlstyle\endcsname\relax
  \providecommand{\doi}[1]{doi: #1}\else
  \providecommand{\doi}{doi: \begingroup \urlstyle{rm}\Url}\fi

\bibitem[Agiza et~al.(2024)Agiza, Neseem, and Reda]{agiza2024mtlora}
Ahmed Agiza, Marina Neseem, and Sherief Reda.
\newblock {MTLoRA}: A low-rank adaptation approach for efficient multi-task learning.
\newblock In \emph{Proceedings of the IEEE/CVF Conference on Computer Vision and Pattern Recognition}, pages 16196--16205, 2024.

\bibitem[Allshire et~al.(2026)Allshire, Singh, Singh, Rashid, Choi, McAllister, Yu, Chen, Huang, Abbeel, Chen, Duan, Isola, Malik, Shentu, Shi, Wu, and Kanazawa]{allshire2026abc}
Arthur Allshire, Himanshu~Gaurav Singh, Ritvik Singh, Adam Rashid, Hongsuk Choi, David McAllister, Justin Yu, Yiyuan Chen, Huang Huang, Pieter Abbeel, Xi Chen, Rocky Duan, Phillip Isola, Jitendra Malik, Fred Shentu, Guanya Shi, Philipp Wu, and Angjoo Kanazawa.
\newblock Scalable behavior cloning with open data, training, and evaluation.
\newblock In \emph{Proceedings of the 10th Conference on Robot Learning}, 2026.
\newblock To appear.

\bibitem[Barreiros et~al.(2025)Barreiros, Beaulieu, Bhat, Cory, Cousineau, Dai, Fang, Hashimoto, Irshad, Itkina, et~al.]{barreiros2025lbm}
Jose Barreiros, Andrew Beaulieu, Aditya Bhat, Rick Cory, Eric Cousineau, Hongkai Dai, Ching-Hsin Fang, Kunimatsu Hashimoto, Muhammad~Zubair Irshad, Masha Itkina, et~al.
\newblock A careful examination of large behavior models for multitask dexterous manipulation.
\newblock \emph{arXiv preprint arXiv:2507.05331}, 2025.

\bibitem[Bjorck et~al.(2025)Bjorck, Casta{\~n}eda, Cherniadev, Da, Ding, Fan, Fang, Fox, Hu, Huang, Jang, Jiang, Kautz, Li, Lin, Liu, Mandlekar, Narayan, Reed, Tan, Wang, Wang, Wang, Xiang, Xie, Xu, Xu, Ye, Yu, Zhang, Zhao, Zheng, and Zhu]{bjorck2025gr00t}
Johan Bjorck, Fernando Casta{\~n}eda, Nikita Cherniadev, Xingye Da, Runyu Ding, Linxi Fan, Yu Fang, Dieter Fox, Fengyuan Hu, Spencer Huang, Joel Jang, Zhenyu Jiang, Jan Kautz, Zhiqi Li, Kevin Lin, Guilin Liu, Ajay Mandlekar, Avnish Narayan, Scott Reed, You~Liang Tan, Guanzhi Wang, Jing Wang, Qi Wang, Jiannan Xiang, Yuqi Xie, Yinzhen Xu, Zhenjia Xu, Seonghyeon Ye, Zhiding Yu, Hao Zhang, Yizhou Zhao, Ruijie Zheng, and Yuke Zhu.
\newblock {GR00T N1}: An open foundation model for generalist humanoid robots.
\newblock \emph{arXiv preprint arXiv:2503.14734}, 2025.

\bibitem[Black et~al.(2025{\natexlab{a}})Black, Brown, Darpinian, Dhabalia, Driess, Esmail, Equi, Finn, Fusai, Galliker, Ghosh, Groom, Hausman, Ichter, Jakubczak, Jones, Ke, LeBlanc, Levine, Li-Bell, Mothukuri, Nair, Pertsch, Ren, Shi, Smith, Springenberg, Stachowicz, Tanner, Vuong, Walke, Walling, Wang, Yu, and Zhilinsky]{black2025pi05}
Kevin Black, Noah Brown, James Darpinian, Karan Dhabalia, Danny Driess, Adnan Esmail, Michael~Robert Equi, Chelsea Finn, Niccol{\`o} Fusai, Manuel~Y. Galliker, Dibya Ghosh, Lachy Groom, Karol Hausman, Brian Ichter, Szymon Jakubczak, Tim Jones, Liyiming Ke, Devin LeBlanc, Sergey Levine, Adrian Li-Bell, Mohith Mothukuri, Suraj Nair, Karl Pertsch, Allen~Z. Ren, Lucy~Xiaoyang Shi, Laura Smith, Jost~Tobias Springenberg, Kyle Stachowicz, James Tanner, Quan Vuong, Homer Walke, Anna Walling, Haohuan Wang, Lili Yu, and Ury Zhilinsky.
\newblock {$\pi_{0.5}$}: A vision-language-action model with open-world generalization.
\newblock In \emph{Proceedings of the 9th Conference on Robot Learning}, pages 17--40. PMLR, 2025{\natexlab{a}}.

\bibitem[Black et~al.(2025{\natexlab{b}})Black, Brown, Driess, Esmail, Equi, Finn, Fusai, Groom, Hausman, Ichter, Jakubczak, Jones, Ke, Levine, Li-Bell, Mothukuri, Nair, Pertsch, Shi, Smith, Tanner, Vuong, Walling, Wang, and Zhilinsky]{black2025pi0}
Kevin Black, Noah Brown, Danny Driess, Adnan Esmail, Michael~Robert Equi, Chelsea Finn, Niccol{\`o} Fusai, Lachy Groom, Karol Hausman, Brian Ichter, Szymon Jakubczak, Tim Jones, Liyiming Ke, Sergey Levine, Adrian Li-Bell, Mohith Mothukuri, Suraj Nair, Karl Pertsch, Lucy~Xiaoyang Shi, Laura Smith, James Tanner, Quan Vuong, Anna Walling, Haohuan Wang, and Ury Zhilinsky.
\newblock {$\pi_0$}: A vision-language-action flow model for general robot control.
\newblock In \emph{Proceedings of Robotics: Science and Systems}, Los Angeles, CA, USA, 2025{\natexlab{b}}.

\bibitem[Black et~al.(2025{\natexlab{c}})Black, Galliker, and Levine]{black2025rtc}
Kevin Black, Manuel~Y. Galliker, and Sergey Levine.
\newblock Real-time execution of action chunking flow policies.
\newblock In \emph{Advances in Neural Information Processing Systems}, pages 37596--37620, 2025{\natexlab{c}}.

\bibitem[Black et~al.(2025{\natexlab{d}})Black, Ren, Equi, and Levine]{black2026rtc-train}
Kevin Black, Allen~Z. Ren, Michael Equi, and Sergey Levine.
\newblock Training-time action conditioning for efficient real-time chunking.
\newblock \emph{CoRR}, abs/2512.05964, 2025{\natexlab{d}}.

\bibitem[Brohan et~al.(2023)Brohan, Brown, Carbajal, Chebotar, Chen, Choromanski, Ding, Driess, Dubey, Finn, Florence, Fu, Arenas, Gopalakrishnan, Han, Hausman, Herzog, Hsu, Ichter, Irpan, Joshi, Julian, Kalashnikov, Kuang, Leal, Lee, Lee, Levine, Lu, Michalewski, Mordatch, Pertsch, Rao, Reymann, Ryoo, Salazar, Sanketi, Sermanet, Singh, Singh, Soricut, Tran, Vanhoucke, Vuong, Wahid, Welker, Wohlhart, Wu, Xia, Xiao, Xu, Xu, Yu, and Zitkovich]{brohan2023rt2}
Anthony Brohan, Noah Brown, Justice Carbajal, Yevgen Chebotar, Xi Chen, Krzysztof Choromanski, Tianli Ding, Danny Driess, Avinava Dubey, Chelsea Finn, Pete Florence, Chuyuan Fu, Montse~Gonzalez Arenas, Keerthana Gopalakrishnan, Kehang Han, Karol Hausman, Alexander Herzog, Jasmine Hsu, Brian Ichter, Alex Irpan, Nikhil Joshi, Ryan Julian, Dmitry Kalashnikov, Yuheng Kuang, Isabel Leal, Lisa Lee, Tsang-Wei~Edward Lee, Sergey Levine, Yao Lu, Henryk Michalewski, Igor Mordatch, Karl Pertsch, Kanishka Rao, Krista Reymann, Michael Ryoo, Grecia Salazar, Pannag Sanketi, Pierre Sermanet, Jaspiar Singh, Anikait Singh, Radu Soricut, Huong Tran, Vincent Vanhoucke, Quan Vuong, Ayzaan Wahid, Stefan Welker, Paul Wohlhart, Jialin Wu, Fei Xia, Ted Xiao, Peng Xu, Sichun Xu, Tianhe Yu, and Brianna Zitkovich.
\newblock {RT-2}: Vision-language-action models transfer web knowledge to robotic control.
\newblock In \emph{Proceedings of the 7th Conference on Robot Learning}, pages 2165--2183. PMLR, 2023.

\bibitem[Cai et~al.(2026)Cai, Guo, He, Jin, Li, Lin, Liu, Liu, Ma, Ma, Qiu, Qu, Su, Sun, Wang, Wang, Wang, Wu, Xiang, Yang, Ye, Zhang, and Zhou]{cai2026xiaomi0}
Rui Cai, Jun Guo, Xinze He, Piaopiao Jin, Jie Li, Bingxuan Lin, Futeng Liu, Wei Liu, Fei Ma, Kun Ma, Feng Qiu, Heng Qu, Yifei Su, Qiao Sun, Dong Wang, Donghao Wang, Yunhong Wang, Rujie Wu, Diyun Xiang, Yu Yang, Hangjun Ye, Yuan Zhang, and Quanyun Zhou.
\newblock {Xiaomi-Robotics-0}: An open-sourced vision-language-action model with real-time execution.
\newblock \emph{arXiv preprint arXiv:2602.12684}, 2026.

\bibitem[Chen et~al.(2023)Chen, Roberts, Bhatia, Wang, Zhang, Sala, and R{\'e}]{chen2023skillit}
Mayee~F. Chen, Nicholas Roberts, Kush Bhatia, Jue Wang, Ce Zhang, Frederic Sala, and Christopher R{\'e}.
\newblock {Skill-It!} a data-driven skills framework for understanding and training language models.
\newblock In \emph{Advances in Neural Information Processing Systems}, pages 36006--36040, 2023.

\bibitem[Chen et~al.(2025)Chen, Hu, Lourie, Cho, and R{\'e}]{chen2025aioli}
Mayee~F. Chen, Michael~Y. Hu, Nicholas Lourie, Kyunghyun Cho, and Christopher R{\'e}.
\newblock Aioli: A unified optimization framework for language model data mixing.
\newblock In \emph{Proceedings of the International Conference on Learning Representations}, 2025.

\bibitem[Chen et~al.(2026)Chen, Chen, Chen, Cai, Liu, Li, Liang, Lin, Ge, Gu, Deng, Guo, Nian, Xie, Chen, Su, Xu, Liu, Hu, Gao, Wang, Liang, Qin, Yang, Luo, and Mu]{chen2026robotwin}
Tianxing Chen, Zanxin Chen, Baijun Chen, Zijian Cai, Yibin Liu, Zixuan Li, Qiwei Liang, Xianliang Lin, Yiheng Ge, Zhenyu Gu, Weiliang Deng, Yubin Guo, Tian Nian, Xuanbing Xie, Qiangyu Chen, Kailun Su, Tianling Xu, Guodong Liu, Mengkang Hu, Huan-ang Gao, Kaixuan Wang, Zhixuan Liang, Yusen Qin, Xiaokang Yang, Ping Luo, and Yao Mu.
\newblock {RoboTwin 2.0}: A scalable data generator and benchmark with strong domain randomization for robust bimanual robotic manipulation.
\newblock In \emph{Proceedings of the 43rd International Conference on Machine Learning}. PMLR, 2026.

\bibitem[Chen et~al.(2018)Chen, Badrinarayanan, Lee, and Rabinovich]{chen2018gradnorm}
Zhao Chen, Vijay Badrinarayanan, Chen-Yu Lee, and Andrew Rabinovich.
\newblock {GradNorm}: Gradient normalization for adaptive loss balancing in deep multitask networks.
\newblock In \emph{Proceedings of the 35th International Conference on Machine Learning}, pages 794--803. PMLR, 2018.

\bibitem[Chen et~al.(2020)Chen, Ngiam, Huang, Luong, Kretzschmar, Chai, and Anguelov]{chen2020just}
Zhao Chen, Jiquan Ngiam, Yanping Huang, Thang Luong, Henrik Kretzschmar, Yuning Chai, and Dragomir Anguelov.
\newblock Just pick a sign: Optimizing deep multitask models with gradient sign dropout.
\newblock In \emph{Advances in Neural Information Processing Systems}, pages 2039--2050, 2020.

\bibitem[Chi et~al.(2024)Chi, Xu, Pan, Cousineau, Burchfiel, Feng, Tedrake, and Song]{chi2024universal}
Cheng Chi, Zhenjia Xu, Chuer Pan, Eric Cousineau, Benjamin Burchfiel, Siyuan Feng, Russ Tedrake, and Shuran Song.
\newblock Universal manipulation interface: In-the-wild robot teaching without in-the-wild robots.
\newblock In \emph{Proceedings of Robotics: Science and Systems}, Delft, Netherlands, 2024.

\bibitem[Chi et~al.(2025)Chi, Xu, Feng, Cousineau, Du, Burchfiel, Tedrake, and Song]{chi2023diffusion}
Cheng Chi, Zhenjia Xu, Siyuan Feng, Eric Cousineau, Yilun Du, Benjamin Burchfiel, Russ Tedrake, and Shuran Song.
\newblock Diffusion policy: Visuomotor policy learning via action diffusion.
\newblock \emph{The International Journal of Robotics Research}, 44\penalty0 (10-11):\penalty0 1684--1704, 2025.

\bibitem[Choi et~al.(2022)Choi, Lee, Shin, Kim, Kim, and Yoon]{choi2022perception}
Jooyoung Choi, Jungbeom Lee, Chaehun Shin, Sungwon Kim, Hyunwoo Kim, and Sungroh Yoon.
\newblock Perception prioritized training of diffusion models.
\newblock In \emph{Proceedings of the IEEE/CVF Conference on Computer Vision and Pattern Recognition}, pages 11472--11481, 2022.

\bibitem[Domingo-Enrich et~al.(2025)Domingo-Enrich, Drozdzal, Karrer, and Chen]{domingo2025adjoint}
Carles Domingo-Enrich, Michal Drozdzal, Brian Karrer, and Ricky T.~Q. Chen.
\newblock Adjoint matching: Fine-tuning flow and diffusion generative models with memoryless stochastic optimal control.
\newblock In \emph{Proceedings of the International Conference on Learning Representations}, 2025.

\bibitem[Driess et~al.(2025)Driess, Springenberg, Ichter, Yu, Li-Bell, Pertsch, Ren, Walke, Vuong, Shi, and Levine]{driess2025knowledge}
Danny Driess, Jost~Tobias Springenberg, Brian Ichter, Lili Yu, Adrian Li-Bell, Karl Pertsch, Allen~Z. Ren, Homer Walke, Quan Vuong, Lucy~Xiaoyang Shi, and Sergey Levine.
\newblock Knowledge insulating vision-language-action models: Train fast, run fast, generalize better.
\newblock In \emph{Advances in Neural Information Processing Systems}, 2025.

\bibitem[{Dyna Robotics}(2026)]{dyna2026dyna2}
{Dyna Robotics}.
\newblock {Dyna-2}: A 1-million-hour scaling law for world-action models.
\newblock Technical Report, 2026.

\bibitem[Fan et~al.(2024{\natexlab{a}})Fan, Grangier, and Ablin]{fan2024dga}
Simin Fan, David Grangier, and Pierre Ablin.
\newblock Dynamic gradient alignment for online data mixing.
\newblock \emph{arXiv preprint arXiv:2410.02498}, 2024{\natexlab{a}}.

\bibitem[Fan et~al.(2024{\natexlab{b}})Fan, Pagliardini, and Jaggi]{fan2024doge}
Simin Fan, Matteo Pagliardini, and Martin Jaggi.
\newblock {DoGE}: Domain reweighting with generalization estimation.
\newblock In \emph{Proceedings of the 41st International Conference on Machine Learning}, pages 12895--12915. PMLR, 2024{\natexlab{b}}.

\bibitem[Fan et~al.(2025)Fan, Glarou, and Jaggi]{fan2025grape}
Simin Fan, Maria~Ios Glarou, and Martin Jaggi.
\newblock {GRAPE}: Optimize data mixture for group robust multi-target adaptive pretraining.
\newblock In \emph{Advances in Neural Information Processing Systems}, 2025.

\bibitem[{Generalist AI Team}(2025)]{generalist2025gen0}
{Generalist AI Team}.
\newblock {GEN-0}: Embodied foundation models that scale with physical interaction.
\newblock Technical Report, 2025.

\bibitem[{Generalist AI Team}(2026)]{generalist2026gen1}
{Generalist AI Team}.
\newblock {GEN-1}: Scaling embodied foundation models to mastery.
\newblock Technical Report, 2026.

\bibitem[Go et~al.(2023)Go, Kim, Lee, Lee, Oh, Moon, and Choi]{go2023addressing}
Hyojun Go, JinYoung Kim, Yunsung Lee, Seunghyun Lee, Shinhyeok Oh, Hyeongdon Moon, and Seungtaek Choi.
\newblock Addressing negative transfer in diffusion models.
\newblock In \emph{Advances in Neural Information Processing Systems}, pages 27199--27222, 2023.

\bibitem[Grauman et~al.(2022)Grauman, Westbury, Byrne, Chavis, Furnari, Girdhar, Hamburger, Jiang, Liu, Liu, Martin, Nagarajan, Radosavovic, Ramakrishnan, Ryan, Sharma, Wray, Xu, Xu, Zhao, Bansal, Batra, Bonnie, Brodie, Calli, Damen, Feichtenhofer, et~al.]{grauman2022ego4d}
Kristen Grauman, Andrew Westbury, Eugene Byrne, Zachary Chavis, Antonino Furnari, Rohit Girdhar, Jackson Hamburger, Hao Jiang, Miao Liu, Xingyu Liu, Miguel Martin, Tushar Nagarajan, Ilija Radosavovic, Santhosh~Kumar Ramakrishnan, Fiona Ryan, Jayant Sharma, Michael Wray, Mengmeng Xu, Eric~Zhongcong Xu, Chen Zhao, Siddhant Bansal, Dhruv Batra, Vincent Bonnie, Sean Brodie, Berk Calli, Dima Damen, Christoph Feichtenhofer, et~al.
\newblock {Ego4D}: Around the world in 3,000 hours of egocentric video.
\newblock In \emph{Proceedings of the IEEE/CVF Conference on Computer Vision and Pattern Recognition}, pages 18995--19012, 2022.

\bibitem[Gualdoni et~al.(2026)Gualdoni, Laguna, B{\'e}thune, Monteiro, Ablin, and Cuturi]{gualdoni2026dynamics}
Eleonora Gualdoni, Sonia Laguna, Louis B{\'e}thune, Joao Monteiro, Pierre Ablin, and Marco Cuturi.
\newblock {DynaMiCS}: Fine-tuning {LLMs} with performance constraints using dynamic mixtures.
\newblock \emph{arXiv preprint arXiv:2605.10770}, 2026.

\bibitem[Hang et~al.(2023)Hang, Gu, Li, Bao, Chen, Hu, Geng, and Guo]{hang2023efficient}
Tiankai Hang, Shuyang Gu, Chen Li, Jianmin Bao, Dong Chen, Han Hu, Xin Geng, and Baining Guo.
\newblock Efficient diffusion training via {Min-SNR} weighting strategy.
\newblock In \emph{Proceedings of the IEEE/CVF International Conference on Computer Vision}, pages 7441--7451, 2023.

\bibitem[Hu et~al.(2022)Hu, Shen, Wallis, Allen-Zhu, Li, Wang, Wang, and Chen]{hu2022lora}
Edward~J. Hu, Yelong Shen, Phillip Wallis, Zeyuan Allen-Zhu, Yuanzhi Li, Shean Wang, Lu Wang, and Weizhu Chen.
\newblock {LoRA}: Low-rank adaptation of large language models.
\newblock In \emph{Proceedings of the International Conference on Learning Representations}, 2022.

\bibitem[{I2RT Robotics}(2025)]{i2rt2025yam}
{I2RT Robotics}.
\newblock {i2rt}: Python {API} for {I2RT} robots.
\newblock Open-source software repository, 2025.

\bibitem[Kareer et~al.(2025)Kareer, Patel, Punamiya, Mathur, Cheng, Wang, Hoffman, and Xu]{kareer2025egomimic}
Simar Kareer, Dhruv Patel, Ryan Punamiya, Pranay Mathur, Shuo Cheng, Chen Wang, Judy Hoffman, and Danfei Xu.
\newblock {EgoMimic}: Scaling imitation learning via egocentric video.
\newblock In \emph{Proceedings of the IEEE International Conference on Robotics and Automation}, 2025.

\bibitem[Khan(2026)]{khan2026isokinetic}
Tauhid Khan.
\newblock Isokinetic flow matching for pathwise straightening of generative flows.
\newblock \emph{arXiv preprint arXiv:2604.04491}, 2026.

\bibitem[Khazatsky et~al.(2024)Khazatsky, Pertsch, Nair, Balakrishna, Dasari, Karamcheti, Nasiriany, Srirama, Chen, Ellis, Fagan, Hejna, Itkina, Lepert, Ma, Miller, Wu, Belkhale, Dass, Ha, Jain, Lee, Lee, Memmel, Park, Radosavovic, Wang, Zhan, Black, Chi, Hatch, Lin, Lu, Mercat, Rehman, Sanketi, Sharma, Simpson, Vuong, Walke, Wulfe, Xiao, Yang, Yavary, Zhao, et~al.]{khazatsky2024droid}
Alexander Khazatsky, Karl Pertsch, Suraj Nair, Ashwin Balakrishna, Sudeep Dasari, Siddharth Karamcheti, Soroush Nasiriany, Mohan~Kumar Srirama, Lawrence~Yunliang Chen, Kirsty Ellis, Peter~David Fagan, Joey Hejna, Masha Itkina, Marion Lepert, Yecheng~Jason Ma, Patrick~Tree Miller, Jimmy Wu, Suneel Belkhale, Shivin Dass, Huy Ha, Arhan Jain, Abraham Lee, Youngwoon Lee, Marius Memmel, Sungjae Park, Ilija Radosavovic, Kaiyuan Wang, Albert Zhan, Kevin Black, Cheng Chi, Kyle~Beltran Hatch, Shan Lin, Jingpei Lu, Jean Mercat, Abdul Rehman, Pannag~R. Sanketi, Archit Sharma, Cody Simpson, Quan Vuong, Homer~Rich Walke, Blake Wulfe, Ted Xiao, Jonathan~Heewon Yang, Arefeh Yavary, Tony~Z. Zhao, et~al.
\newblock {DROID}: A large-scale in-the-wild robot manipulation dataset.
\newblock In \emph{Proceedings of Robotics: Science and Systems}, Delft, Netherlands, 2024.

\bibitem[Kim et~al.(2025{\natexlab{a}})Kim, Ki, Shim, and Lee]{kim2025adaptive}
Myunsoo Kim, Donghyeon Ki, Seong-Woong Shim, and Byung-Jun Lee.
\newblock Adaptive non-uniform timestep sampling for accelerating diffusion model training.
\newblock In \emph{Proceedings of the IEEE/CVF Conference on Computer Vision and Pattern Recognition}, pages 2513--2522, 2025{\natexlab{a}}.

\bibitem[Kim et~al.(2024)Kim, Pertsch, Karamcheti, Xiao, Balakrishna, Nair, Rafailov, Foster, Lam, Sanketi, Vuong, Kollar, Burchfiel, Tedrake, Sadigh, Levine, Liang, and Finn]{kim2024openvla}
Moo~Jin Kim, Karl Pertsch, Siddharth Karamcheti, Ted Xiao, Ashwin Balakrishna, Suraj Nair, Rafael Rafailov, Ethan Foster, Grace Lam, Pannag Sanketi, Quan Vuong, Thomas Kollar, Benjamin Burchfiel, Russ Tedrake, Dorsa Sadigh, Sergey Levine, Percy Liang, and Chelsea Finn.
\newblock {OpenVLA}: An open-source vision-language-action model.
\newblock In \emph{Proceedings of the 8th Conference on Robot Learning}, pages 2679--2713. PMLR, 2024.

\bibitem[Kim et~al.(2025{\natexlab{b}})Kim, Finn, and Liang]{kim2025openvlaoft}
Moo~Jin Kim, Chelsea Finn, and Percy Liang.
\newblock Fine-tuning vision-language-action models: Optimizing speed and success.
\newblock In \emph{Proceedings of Robotics: Science and Systems}, Los Angeles, CA, USA, 2025{\natexlab{b}}.

\bibitem[Liang et~al.(2025)Liang, Chen, and Li]{liang2025gainlora}
Yan-Shuo Liang, Jia-Rui Chen, and Wu-Jun Li.
\newblock Gated integration of low-rank adaptation for continual learning of large language models.
\newblock In \emph{Advances in Neural Information Processing Systems}, 2025.

\bibitem[Lin et~al.(2025)Lin, Hu, Sheng, Wen, You, and Gao]{lin2025datascaling}
Fanqi Lin, Yingdong Hu, Pingyue Sheng, Chuan Wen, Jiacheng You, and Yang Gao.
\newblock Data scaling laws in imitation learning for robotic manipulation.
\newblock In \emph{Proceedings of the International Conference on Learning Representations}, 2025.

\bibitem[Lin et~al.(2026)Lin, Wang, Guo, Huang, Huang, Zhang, Yamada, Tu, Ren, and Zhang]{lin2026nexusflow}
Fangzhou Lin, Yuping Wang, Yuliang Guo, Zixun Huang, Xinyu Huang, Haichong Zhang, Kazunori Yamada, Zhengzhong Tu, Liu Ren, and Ziming Zhang.
\newblock {NexusFlow}: Unifying disparate tasks under partial supervision via invertible flow networks.
\newblock In \emph{Proceedings of the IEEE/CVF Conference on Computer Vision and Pattern Recognition}, pages 3761--3771, 2026.

\bibitem[Lipman et~al.(2023)Lipman, Chen, Ben-Hamu, Nickel, and Le]{lipman2023flow}
Yaron Lipman, Ricky T.~Q. Chen, Heli Ben-Hamu, Maximilian Nickel, and Matt Le.
\newblock Flow matching for generative modeling.
\newblock In \emph{Proceedings of the International Conference on Learning Representations}, 2023.

\bibitem[Liu et~al.(2021)Liu, Liu, Jin, Stone, and Liu]{liu2021conflict}
Bo Liu, Xingchao Liu, Xiaojie Jin, Peter Stone, and Qiang Liu.
\newblock Conflict-averse gradient descent for multi-task learning.
\newblock In \emph{Advances in Neural Information Processing Systems}, pages 18878--18890, 2021.

\bibitem[Liu et~al.(2019)Liu, Johns, and Davison]{liu2019end}
Shikun Liu, Edward Johns, and Andrew~J. Davison.
\newblock End-to-end multi-task learning with attention.
\newblock In \emph{Proceedings of the IEEE/CVF Conference on Computer Vision and Pattern Recognition}, pages 1871--1880, 2019.

\bibitem[Liu et~al.(2025)Liu, Wu, Li, Tan, Chen, Wang, Xu, Su, and Zhu]{liu2025rdt}
Songming Liu, Lingxuan Wu, Bangguo Li, Hengkai Tan, Huayu Chen, Zhengyi Wang, Ke Xu, Hang Su, and Jun Zhu.
\newblock {RDT-1B}: A diffusion foundation model for bimanual manipulation.
\newblock In \emph{Proceedings of the International Conference on Learning Representations}, 2025.

\bibitem[Liu et~al.(2023)Liu, Gong, and Liu]{liu2023flow}
Xingchao Liu, Chengyue Gong, and Qiang Liu.
\newblock Flow straight and fast: Learning to generate and transfer data with rectified flow.
\newblock In \emph{Proceedings of the International Conference on Learning Representations}, 2023.

\bibitem[Navon et~al.(2022)Navon, Shamsian, Achituve, Maron, Kawaguchi, Chechik, and Fetaya]{navon2022multi}
Aviv Navon, Aviv Shamsian, Idan Achituve, Haggai Maron, Kenji Kawaguchi, Gal Chechik, and Ethan Fetaya.
\newblock Multi-task learning as a bargaining game.
\newblock In \emph{Proceedings of the 39th International Conference on Machine Learning}, pages 16428--16446. PMLR, 2022.

\bibitem[Nishi et~al.(2024)Nishi, Kim, Li, and Pfister]{nishi2024joint}
Kento Nishi, Junsik Kim, Wanhua Li, and Hanspeter Pfister.
\newblock Joint-task regularization for partially labeled multi-task learning.
\newblock In \emph{Proceedings of the IEEE/CVF Conference on Computer Vision and Pattern Recognition}, pages 16152--16162, 2024.

\bibitem[{Octo Model Team} et~al.(2024){Octo Model Team}, Ghosh, Walke, Pertsch, Black, Mees, Dasari, Hejna, Xu, Luo, Kreiman, Tan, Chen, Sanketi, Vuong, Xiao, Sadigh, Finn, and Levine]{team2024octo}
{Octo Model Team}, Dibya Ghosh, Homer Walke, Karl Pertsch, Kevin Black, Oier Mees, Sudeep Dasari, Joey Hejna, Charles Xu, Jianlan Luo, Tobias Kreiman, You~Liang Tan, Lawrence~Yunliang Chen, Pannag Sanketi, Quan Vuong, Ted Xiao, Dorsa Sadigh, Chelsea Finn, and Sergey Levine.
\newblock Octo: An open-source generalist robot policy.
\newblock In \emph{Proceedings of Robotics: Science and Systems}, Delft, Netherlands, 2024.

\bibitem[{Open X-Embodiment Collaboration}(2024)]{o2024open}
{Open X-Embodiment Collaboration}.
\newblock Open {X}-embodiment: Robotic learning datasets and {RT-X} models.
\newblock In \emph{Proceedings of the IEEE International Conference on Robotics and Automation}, pages 6892--6903, 2024.

\bibitem[Par{\'e}s-Morlans et~al.(2026)Par{\'e}s-Morlans, Kuhn, Liu, Longhini, and Bohg]{pares2026demystifying}
Carlota Par{\'e}s-Morlans, Nils Kuhn, Y.~Isabel Liu, Alberta Longhini, and Jeannette Bohg.
\newblock Demystifying when and why {VLAs} fail in contact-rich tasks and how to fix them.
\newblock \emph{arXiv preprint arXiv:2608.01402}, 2026.

\bibitem[Sener and Koltun(2018)]{sener2018multi}
Ozan Sener and Vladlen Koltun.
\newblock Multi-task learning as multi-objective optimization.
\newblock In \emph{Advances in Neural Information Processing Systems}, pages 525--536, 2018.

\bibitem[Shi et~al.(2023)Shi, Li, Zhang, Chen, and Wu]{shi2023recon}
Guangyuan Shi, Qimai Li, Wenlong Zhang, Jiaxin Chen, and Xiao-Ming Wu.
\newblock Recon: Reducing conflicting gradients from the root for multi-task learning.
\newblock In \emph{Proceedings of the International Conference on Learning Representations}, 2023.

\bibitem[Tian et~al.(2024)Tian, Shi, Guo, Li, and Xu]{tian2024hydralora}
Chunlin Tian, Zhan Shi, Zhijiang Guo, Li Li, and Cheng-Zhong Xu.
\newblock {HydraLoRA}: An asymmetric {LoRA} architecture for efficient fine-tuning.
\newblock In \emph{Advances in Neural Information Processing Systems}, pages 9565--9584, 2024.

\bibitem[Tian et~al.(2026)Tian, Ledent, and Sun]{tian2026mtlora}
Zichen Tian, Antoine Ledent, and Qianru Sun.
\newblock Scalable multi-task low-rank model adaptation.
\newblock In \emph{Proceedings of the International Conference on Learning Representations}, 2026.

\bibitem[Vandenhende et~al.(2020)Vandenhende, Georgoulis, and Van~Gool]{vandenhende2020mti}
Simon Vandenhende, Stamatios Georgoulis, and Luc Van~Gool.
\newblock {MTI-Net}: Multi-scale task interaction networks for multi-task learning.
\newblock In \emph{Proceedings of the European Conference on Computer Vision}, pages 527--543, 2020.

\bibitem[Wang et~al.(2025)Wang, Shi, Zhou, Li, Yuan, Shang, Peng, Zhang, and You]{wang2025speed}
Kai Wang, Mingjia Shi, Yukun Zhou, Zekai Li, Zhihang Yuan, Yuzhang Shang, Xiaojiang Peng, Hanwang Zhang, and Yang You.
\newblock A closer look at time steps is worthy of triple speed-up for diffusion model training.
\newblock In \emph{Proceedings of the IEEE/CVF Conference on Computer Vision and Pattern Recognition}, pages 12934--12944, 2025.

\bibitem[Wang et~al.(2024)Wang, Chen, Zhao, and He]{wang2024hpt}
Lirui Wang, Xinlei Chen, Jialiang Zhao, and Kaiming He.
\newblock Scaling proprioceptive-visual learning with heterogeneous pre-trained transformers.
\newblock In \emph{Advances in Neural Information Processing Systems}, pages 124420--124450, 2024.

\bibitem[Wei et~al.(2026)Wei, Pfaff, Cohn, Day{\i}, Daskalakis, Daras, and Tedrake]{wei2026ambient}
Adam Wei, Nicholas Pfaff, Thomas Cohn, Arif~Kerem Day{\i}, Constantinos Daskalakis, Giannis Daras, and Russ Tedrake.
\newblock Ambient diffusion policy: Imitation learning from suboptimal data in robotics.
\newblock \emph{arXiv preprint arXiv:2606.12365}, 2026.

\bibitem[Wu et~al.(2024)Wu, Huang, and Wei]{wu2024mole}
Xun Wu, Shaohan Huang, and Furu Wei.
\newblock Mixture of {LoRA} experts.
\newblock In \emph{Proceedings of the International Conference on Learning Representations}, 2024.

\bibitem[{Xiaomi Robotics}(2026)]{xiaomi2026robotics1}
{Xiaomi Robotics}.
\newblock {Xiaomi-Robotics-1}: Scaling vision-language-action models with over 100{K} hours of real-world trajectories.
\newblock \emph{arXiv preprint arXiv:2607.15330}, 2026.

\bibitem[Xie et~al.(2023)Xie, Pham, Dong, Du, Liu, Lu, Liang, Le, Ma, and Yu]{xie2023doremi}
Sang~Michael Xie, Hieu Pham, Xuanyi Dong, Nan Du, Hanxiao Liu, Yifeng Lu, Percy Liang, Quoc~V. Le, Tengyu Ma, and Adams~Wei Yu.
\newblock {DoReMi}: Optimizing data mixtures speeds up language model pretraining.
\newblock In \emph{Advances in Neural Information Processing Systems}, pages 69798--69818, 2023.

\bibitem[Yang et~al.(2024)Yang, Zhang, Zhang, Liu, Xu, Zhang, Meng, Ermon, and Cui]{yang2024consistency}
Ling Yang, Zixiang Zhang, Zhilong Zhang, Xingchao Liu, Minkai Xu, Wentao Zhang, Chenlin Meng, Stefano Ermon, and Bin Cui.
\newblock Consistency flow matching: Defining straight flows with velocity consistency.
\newblock \emph{arXiv preprint arXiv:2407.02398}, 2024.

\bibitem[Ye and Xu(2024)]{ye2024diffusionmtl}
Hanrong Ye and Dan Xu.
\newblock {DiffusionMTL}: Learning multi-task denoising diffusion model from partially annotated data.
\newblock In \emph{Proceedings of the IEEE/CVF Conference on Computer Vision and Pattern Recognition}, pages 27960--27969, 2024.

\bibitem[Ye et~al.(2026{\natexlab{a}})Ye, Zhao, Xu, Wang, Dong, Ge, Xue, Kolligs, Dutt, Nagavalli, Samad, Sukhatme, Deshmukh, Wang, and Guo]{ye2026zsight}
Junjie Ye, Yiqi Zhao, Muchen Xu, Celina~Shiyu Wang, Hao Dong, Ruohai Ge, Rong Xue, Benjamin~J Kolligs, Aditya Dutt, Sasanka Nagavalli, Nassim~A. Samad, Gaurav~S. Sukhatme, Jyotirmoy~V. Deshmukh, Yue Wang, and Yuliang Guo.
\newblock $z$-sight: Unifying vision-language-action and latent world modeling.
\newblock \emph{arXiv preprint arXiv:2611.24940}, 2026{\natexlab{a}}.

\bibitem[Ye et~al.(2026{\natexlab{b}})Ye, Fu, Lv, Hou, Cen, Kong, Zheng, Chen, Liu, Cao, Lou, Chow, Sun, Wang, Ge, Chi, Zhang, Pang, Zhong, Han, Lu, Yuan, Chen, Wang, Mu, Liu, Yang, Luo, and Zhang]{ye2026datapyr}
Yifan Ye, Yankai Fu, Yaoxu Lv, Bohan Hou, Jun Cen, Lingdong Kong, Duo Zheng, Tianxing Chen, Jiaming Liu, Ziang Cao, Yunfan Lou, Wei Chow, Xian Sun, Yingshuo Wang, Kuangzhi Ge, Xiaowei Chi, Xidong Zhang, Zhibo Pang, Yiwu Zhong, Sirui Han, Zhihe Lu, Weihao Yuan, Qifeng Chen, Michael~Yu Wang, Yao Mu, Ziwei Liu, Jianfei Yang, Ping Luo, and Shanghang Zhang.
\newblock Data pyramid for embodied manipulation: A survey.
\newblock \emph{arXiv preprint arXiv:2607.24744}, 2026{\natexlab{b}}.

\bibitem[Yu et~al.(2020)Yu, Kumar, Gupta, Levine, Hausman, and Finn]{yu2020gradient}
Tianhe Yu, Saurabh Kumar, Abhishek Gupta, Sergey Levine, Karol Hausman, and Chelsea Finn.
\newblock Gradient surgery for multi-task learning.
\newblock In \emph{Advances in Neural Information Processing Systems}, pages 5824--5836, 2020.

\bibitem[Zamir et~al.(2018)Zamir, Sax, Shen, Guibas, Malik, and Savarese]{zamir2018taskonomy}
Amir~R. Zamir, Alexander Sax, William Shen, Leonidas~J. Guibas, Jitendra Malik, and Silvio Savarese.
\newblock Taskonomy: Disentangling task transfer learning.
\newblock In \emph{Proceedings of the IEEE Conference on Computer Vision and Pattern Recognition}, pages 3712--3722, 2018.

\bibitem[Zhao et~al.(2023)Zhao, Kumar, Levine, and Finn]{zhao2023learning}
Tony~Z. Zhao, Vikash Kumar, Sergey Levine, and Chelsea Finn.
\newblock Learning fine-grained bimanual manipulation with low-cost hardware.
\newblock In \emph{Proceedings of Robotics: Science and Systems}, Daegu, Republic of Korea, 2023.

\end{thebibliography}
}


\clearpage
\appendix

\section{Mathematical Derivations and Flow-Time Parameterizations}
\label{app:method-details}

This section derives the first-order validation link underlying our alignment
metric (\cref{app:influence-derivation}), the Gibbs dual formulation and KKT
safeguards of the joint curriculum controller (\cref{app:controller-derivation}),
variance-reduced quantile probing (\cref{app:probe-sampling}), and smooth
continuous-time alternatives to hard quantile bins
(\cref{app:alternative-time-representations}).

\subsection{First-order gradient alignment derivation}
\label{app:influence-derivation}

Let $L^{\mathrm{val}}_j(\theta)$ denote the held-out loss for task $j$, with
gradient $g^{\mathrm{val}}_j=\nabla_\theta L^{\mathrm{val}}_j(\theta)$ and
Hessian $H^{\mathrm{val}}_j=\nabla^2_\theta L^{\mathrm{val}}_j(\theta)$. A
training-cell step $\theta'=\theta-\eta g^{\mathrm{tr}}_{i,b}$ yields
\begin{equation}
    L^{\mathrm{val}}_j(\theta')-L^{\mathrm{val}}_j(\theta)
    =-\eta(g^{\mathrm{val}}_j)^\top g^{\mathrm{tr}}_{i,b}
    +\tfrac{\eta^2}{2}(g^{\mathrm{tr}}_{i,b})^\top H^{\mathrm{val}}_j g^{\mathrm{tr}}_{i,b}
    +O(\eta^3).
    \label{eq:influence-taylor}
\end{equation}
Substituting \cref{eq:gradient-influence} rewrites the first-order term as
$-\eta\lVert g^{\mathrm{val}}_j\rVert_2 A_{j,i,b}$, whose expectation under
$(i,b)\sim q$ is $-\eta\lVert g^{\mathrm{val}}_j\rVert_2G_j(q)$. Maximizing
$G_j(q)$ thus maximizes predicted one-step validation descent on task $j$ up to
a positive task-specific factor.

\subsection{Derivation and solution of the controller}
\label{app:controller-derivation}

Write $A_j(c)$ for the alignment of cell $c=(i,b)$ and
$c_j=G_j(q_0)-\delta_j$. Introducing multipliers $\mu_j\geq0$ for the
no-regression constraints in \cref{eq:controller-primal} gives the Lagrangian
\begin{equation}
    \mathcal{L}(q,\mu)
    =
    \sum_j(w_j+\mu_j)\mathbb{E}_q[A_j]
    -\tau D_{\mathrm{KL}}(q\Vert q_0)
    -\sum_j\mu_jc_j .
    \label{eq:controller-lagrangian}
\end{equation}
For fixed $\mu$, maximizing over $q\in\Delta^{TB}$ uses the standard variational
identity
\begin{equation}
    \max_q\left\{\mathbb{E}_q[f]
    -\tau D_{\mathrm{KL}}(q\Vert q_0)\right\}
    =
    \tau\log\mathbb{E}_{q_0}\!\left[e^{f/\tau}\right],
    \label{eq:gibbs-identity}
\end{equation}
attained at $q(c)\propto q_0(c)e^{f(c)/\tau}$. Setting
$f(c)=\sum_j(w_j+\mu_j)A_j(c)$ yields the Gibbs tilt in
\cref{eq:gibbs-controller} and the convex dual objective $D(\mu)$ in
\cref{eq:controller-dual}.

Differentiating $D(\mu)$ gives
\begin{equation}
    \frac{\partial D}{\partial\mu_j}
    =G_j(q_\mu)-c_j,\qquad
    \nabla^2D(\mu)
    =\frac{1}{\tau}\operatorname{Cov}_{q_\mu}(A),
    \label{eq:dual-derivatives}
\end{equation}
confirming convexity ($\nabla^2 D\succeq 0$) and showing that the dual gradient
equals the constraint slack. We minimize $D(\mu)$ via bound-constrained L-BFGS-B
warm-started from the previous probe with log-sum-exp stabilization, accepting
$q^\star$ only if primal feasibility and complementary slackness hold:
\begin{equation}
    G_j(q^\star)-c_j\geq-\varepsilon,\qquad
    \left|\mu_j^\star\big(G_j(q^\star)-c_j\big)\right|
    \leq\varepsilon .
\end{equation}
If either check fails, the sampler safely reverts to $q_0$ until the next probe.

\subsection{Stratified gradient probes and quantile sampling}
\label{app:probe-sampling}

\paragraph{Validation probes.}
To estimate \cref{eq:validation-gradient} under the fixed prior $r_0$ (CDF
$F_0$) with low Monte Carlo variance, we stratify each validation batch of size
$N$ in quantile space:
\begin{equation}
    u_n=\frac{\sigma(n)-1+\xi_n}{N},\quad
    \xi_n\sim\operatorname{Uniform}(0,1),\quad
    t_n=F_0^{-1}(u_n),
    \label{eq:stratified-validation-time}
\end{equation}
where a random permutation $\sigma$ decorrelates flow time from episode order.
Holding held-out episodes, quantiles, and noise realizations fixed across probes
isolates genuine representation shifts from sampling noise.

\paragraph{Training-cell probes.}
Within a quantile bin $\mathcal{B}_b=[l_b,h_b)$, conditional sampling from
$r_0(\cdot\mid\mathcal{B}_b)$ reduces to inverse-CDF sampling:
\begin{equation}
    u\sim\operatorname{Uniform}\!\left(F_0(l_b),F_0(h_b)\right),
    \qquad t=F_0^{-1}(u).
    \label{eq:conditional-bin-sampling}
\end{equation}
Under $\pi_{0.5}$'s transformed prior $x\sim\operatorname{Beta}(1.5,1)$ with
$t=0.001+0.999x$, equal-width $t$-bins carry uneven mass, whereas equal-quantile
bins ensure uniform prior cell mass $r_0(b)=1/B$ via
\begin{equation}
    F_0(t)=\left(\frac{t-0.001}{0.999}\right)^{1.5},\quad
    F_0^{-1}(u)=0.001+0.999u^{2/3}.
    \label{eq:flow-time-cdf}
\end{equation}
Near-zero validation norms or non-finite probe values trigger automatic fallback
to $q_0$.

\paragraph{Unweighted curriculum realization.}
During training, drawing $(i,b)\sim q^\star$ and $t$ via
\cref{eq:conditional-bin-sampling} intentionally omits importance weights
$q_0/q^\star$: multiplying by $q_0/q^\star$ would recover the baseline gradient
expectation under $q_0$ and nullify the alignment gain optimized in
\cref{eq:controller-primal}.

\subsection{Alternative continuous flow-time representations}
\label{app:alternative-time-representations}

While disjoint quantile bins capture the full joint controller with zero
smoothing hyperparameters, continuous parameterizations in uniform quantile
coordinates $u=F_0(t)$ obey the same convex duality.

\paragraph{Bernstein soft bins.}
Replacing hard bins with overlapping Beta basis densities
$\beta_k(u)=\operatorname{Beta}(u;k+1,K-k+1)$ ($k=0,\ldots,K$) defines
\begin{equation}
    q(i,u)=\sum_{k=0}^{K}\theta_{i,k}\beta_k(u),\qquad
    \sum_{i,k}\theta_{i,k}=1,
\end{equation}
with uniform prior $\theta^0_{i,k}=p_0(i)/(K+1)$ and basis moments
$m_{j,i,k}=\int\beta_k(u)A_j(i,u)\,du$. Penalizing
$D_{\mathrm{KL}}(\theta\Vert\theta^0)$ (an upper bound on density KL) yields the
identical Gibbs dual over $\theta$, with exact ancestral sampling
$(i,k)\sim\theta^\star$, $u\sim\beta_k$.

\paragraph{Spline tilt.}
Evaluating $A_j(i,u)$ at fixed quantiles and fitting a regularized cubic spline
preserves the continuous Gibbs tilt
\begin{equation}
    q^\star(i,u)\propto
    p_0(i)\exp\!\left[
    \frac{1}{\tau}\sum_j(w_j+\mu_j^\star)A_j(i,u)\right],
\end{equation}
with partition functions, dual slacks, and inverse-CDF draws computed on a fine
1D grid at negligible cost. Because both variants add basis hyperparameters
without changing the underlying dual geometry, we use $B=8$ hard quantile bins
throughout.


\section{Per-Backbone Training and Hardware Details}
\label{app:training-hyperparams}

\begin{figure*}[t]
    \centering
    \includegraphics[width=\textwidth]{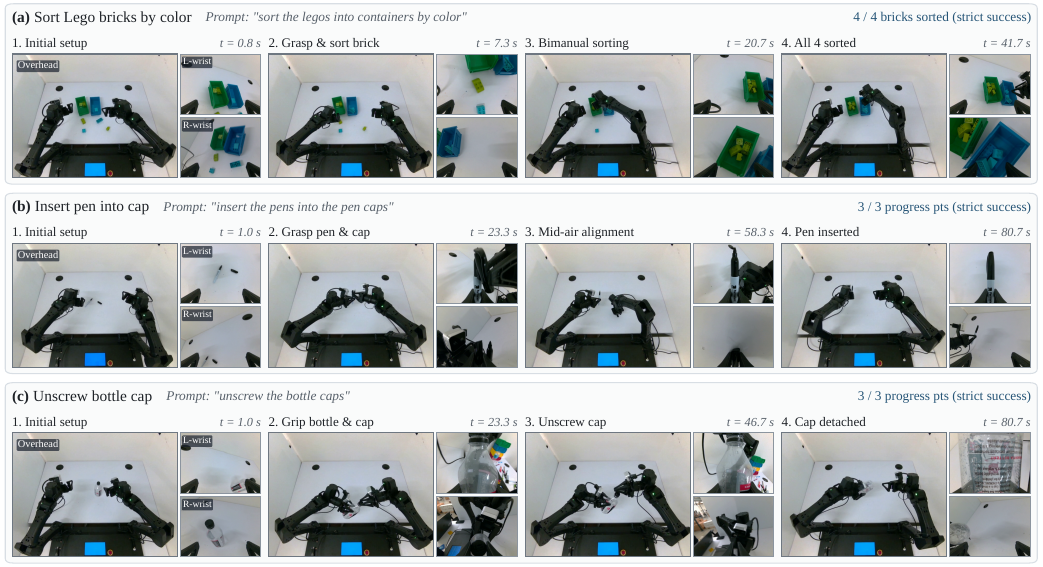}
    \caption{\textbf{Chronological closed-loop physical policy rollouts on our I2RT YAM-Ultra workstation.}
    Each row shows four execution stages from a closed-loop $\pi_{0.5}^{\dagger}$ (\emph{MT+SuGA}) evaluation rollout, displaying the synchronized overhead view (left) alongside the egocentric left-wrist and right-wrist camera streams (right): \textbf{(a)} sorting two green and two blue Lego bricks into color-matched containers ($4/4$ bricks sorted), \textbf{(b)} grasping and mid-air bimanual mating of a black marker pen into its cap ($3/3$ progress points), and \textbf{(c)} bimanual bottle stabilization and threaded cap unscrewing ($3/3$ progress points).}
    \label{fig:abc-real-rollouts}
\end{figure*}

Within each policy family and benchmark, \emph{MT} and \emph{MT+SuGA} share
identical batch sizes, training steps, optimizers, learning-rate schedules,
weight decay, and flow/RTC settings following each backbone's native recipe
($\pi_{0.5}$~\cite{black2025pi05}, ABC-DiT~\cite{allshire2026abc},
XR-1~\cite{xiaomi2026robotics1}), training longer than single-task \emph{ST} so
every skill converges under uniform $p_0(i)=1/T$. Action spaces follow each
benchmark's native control interface: joint positions on ABC-Sim ($\pi_{0.5}$,
ABC-DiT; joints plus forward-kinematics (FK) end-effector (EEF) poses on
dual-head XR-1), relative EEF poses on RoboTwin~2.0 ($\pi_{0.5}$; EEF plus
joints on XR-1), and FK-retargeted (\texttt{yam\_ultra\_flexible\_4310})
relative EEF chunks ($\pi_{0.5}$) or EEF-plus-joint targets (XR-1) executed
closed-loop via inverse kinematics (IK) on ABC-Real.

\subsection{\texorpdfstring{$\pi_{0.5}$}{pi0.5}}
\textbf{Shared recipe.} All $\pi_{0.5}$ policies fine-tune the pretrained base
checkpoint~\cite{black2025pi05} with AdamW and cosine LR
$5{\times}10^{-5}\to5{\times}10^{-6}$, predicting 30-step action chunks
(50-step on RoboTwin~2.0) via 10 Euler steps; SuGA probes every $K=2000$ steps
across $B=8$ quantile bins ($\delta_j=0$, baseline-centered RMS normalization
with $\tau\in\{1.0,2.0\}$ and EMA $0.7$--$0.8$ on ABC-Sim/ABC-Real, and raw
influence $\tau=0.1$ on controller-only RoboTwin~2.0). $\pi_{0.5}^{\dagger}$
enables training-time RTC~\cite{black2026rtc-train} (max training prefix 8,
prefix-noise $0.02$; inference prefix 4, horizon 16, lead 4).
\textbf{ABC-Sim.} Letterboxed multi-view RGB, joint states, and prompts over
100 seeded worlds/task at global batch size 256 (20k \emph{ST}; 40k
\emph{MT}/\emph{MT+SuGA});
\emph{All Mod.\ (Full)} (\cref{tab:abc-sim-main,tab:abc-sim-full}) attaches
routed LoRA ($r=64,\alpha=64$) and modular gates
($\tau_{\mathrm{gate}}=2.0,\alpha_{\min}=0.5$) across
$\mathcal{M}=\{\text{Vision},\text{Language},\text{Flow expert},\text{Heads}\}$,
while \emph{VLM (Econ.)} (\cref{tab:abc-sim-full}) restricts LoRA to
$\{\text{Vision},\text{Language}\}$.
\textbf{RoboTwin~2.0.} Bimanual Aloha-AgileX over 50 clean plus 500
domain-randomized demos/task (global batch size 128, 20k steps for
\emph{MT}/\emph{MT+SuGA}); \emph{MT+SuGA} runs only the forward controller
($0$ LoRA parameters, no gating).
\textbf{ABC-Real.} Synchronized $224\times224$ overhead and dual-wrist RGB,
EEF/gripper proprioception (dropout $0.3$), and prompts predicting 20-D
bimanual relative EEF chunks (6D rotation, 3D translation, grippers) at
$30\,\text{Hz}$ for 20k steps over 5,627 episodes, transferring the full
ABC-Sim SuGA configuration ($r=64,\alpha=64$, $\tau_{\mathrm{gate}}=2.0$,
$\alpha_{\min}=0.5$).

\subsection{ABC-DiT}
Following~\cite{allshire2026abc}, ABC-DiT$^{\dagger}$ fine-tunes the 2B
ABC-DiT checkpoint on \textbf{ABC-Sim} with native RTC (training max prefix 8;
evaluation prefix 4, lead 4), global batch size 180, AdamW ($\beta=(0.9,0.95)$,
weight decay $0.01$), and cosine LR $10^{-4}\to10^{-5}$ (1k warmup) alongside
the 200k-step 20-task \emph{MT-All} parent (25k \emph{ST}; 40k
\emph{MT}/\emph{MT+SuGA}). \emph{MT+SuGA} adds prefix-noise $0.02$ and modular
gating ($\tau_{\mathrm{gate}}=2.0,\alpha_{\min}=0.75$) across
$\mathcal{M}=\{\text{Vision},\text{Conditioning},\text{DiT Trunk},\text{Action Head}\}$,
with routed LoRA ($r=16,\alpha=16$) across \emph{All Mod.\ (Full)}
(\cref{tab:abc-sim-main,tab:abc-sim-full}) or restricted to
$\{\text{Vision},\text{Conditioning}\}$ (\emph{Econ.}, \cref{tab:abc-sim-full}).

\subsection{XR-1}
\textbf{Shared recipe.} Xiaomi-Robotics-1 (XR-1)~\cite{xiaomi2026robotics1}
fine-tunes \texttt{Xiaomi-Robotics-1-5B} (\texttt{Qwen3-VL-4B-Instruct} +
flow-matching DiT expert) with AdamW ($\beta=(0.9,0.95)$, weight decay $0.1$,
grad clip $1.0$) and cosine LR $2{\times}10^{-5}\to5{\times}10^{-6}$ (500-step
warmup from $5{\times}10^{-7}$); XR-1$^{\dagger}$ matches $\pi_{0.5}^{\dagger}$'s
RTC schedule while supervising both EEF pose and joint targets (grippers in
$[0,1]$).
\textbf{ABC-Sim \& ABC-Real.} Global batch size 48 for 30k (\emph{ST}) and 50k
(\emph{MT}/\emph{MT+SuGA}) steps across
$\mathcal{M}=\{\text{Vision},\text{VLM Language},\text{Conditioning/Heads},\text{DiT}\}$:
on ABC-Sim (\cref{tab:abc-sim-main,tab:abc-sim-full}), \emph{off (Econ.)} uses
only the joint controller ($0$ LoRA parameters) whereas \emph{All Mod.\ (Full)}
adds routed LoRA ($r=16,\alpha=16$,
$\tau_{\mathrm{gate}}=2.0,\alpha_{\min}=0.75$); on ABC-Real, \emph{MT+SuGA}
uses \emph{All Mod.} ($r=16,\alpha=32$, adapter LR $10^{-4}$,
$\tau_{\mathrm{gate}}=1.5,\alpha_{\min}=0.75$).
\textbf{RoboTwin~2.0.} Global batch size 128 for 20k (\emph{ST}) and 40k
(\emph{MT}, \emph{MT+SuGA}) steps using only the joint controller ($0$ LoRA
parameters, no gating).

\subsection{ABC-Real Workstation Setup and Physical Rollouts}
\label{app:abc-real-rollouts}

\cref{fig:abc-real-rollouts} shows four-stage closed-loop execution
trajectories on our I2RT YAM-Ultra workstation~\cite{i2rt2025yam} across the
three skills in \cref{sec:abc-real} (\cref{tab:abc-real-main}). Whereas
crowd-sourced ABC-130K demonstrations span heterogeneous booths, camera mounts,
and lighting (\cref{fig:abc-real-tasks}, top), all policies are evaluated over
20 matched trials per skill inside a standardized white enclosure with identical
initial layouts. The stage progression clarifies the failure modes in
\cref{tab:abc-real-main}: naive $\pi_{0.5}^{\dagger}$ (\emph{MT}) stalls before
bimanual lift on \emph{Pens} (Stage~2) and after initial bottle grip on
\emph{Caps} (failing rotary detachment in Stages~3--4), whereas \emph{MT+SuGA}
maintains millimeter-level wrist alignment through completion across all three
skills.

\FloatBarrier


\section{Extended Analysis, Post-Training Regimes, and Efficiency}
\label{app:analysis}

Expanding on \textbf{Q5} (\cref{sec:summary-diagnostics}), this section examines
why joint task--flow scheduling and modular trunk gates outperform marginal or
static heuristics over training (\cref{app:schedule-dynamics}), how pretraining
priors, natural task conflict, and target domain gap separate multi-task
post-training into three regimes (\cref{app:conflict-diagnostics}), how
conflict-diagnosed economical (\emph{Econ.}) scopes compare against full
adaptation (\cref{app:econ-ablation}), and what parameter, storage, and
wall-time overhead SuGA incurs (\cref{app:efficiency}).

\subsection{Curriculum and modular gate dynamics~(Q5a)}
\label{app:schedule-dynamics}

\begin{figure*}[t]
    \centering
    \includegraphics[width=\textwidth]{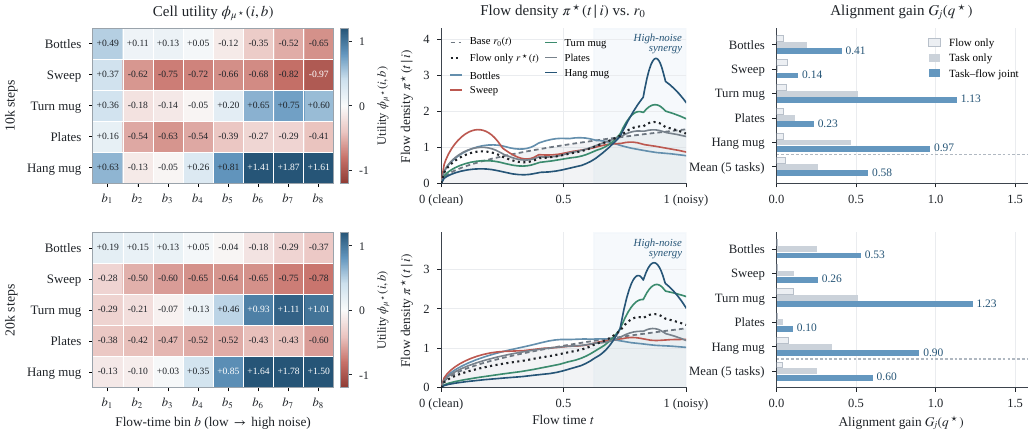}
    \caption{\textbf{Why joint task--flow scheduling $\pi^\star(t\mid i)$ outperforms marginal curriculum control on ABC-Sim} ($\pi_{0.5}$ at 10k steps, top, and 20k steps, bottom).
    \textbf{Left:} Cross-task cell utility $\phi_{\mu^\star}(i,b)$ reverses sign in opposite directions across tasks and flow noise at both 10k and 20k steps: precision tasks (\emph{Bottles}, \emph{Sweep}) favor low-noise refinement bins ($b_1$--$b_3$), whereas \emph{Turn mug} and \emph{Hang mug} act as strong velocity donors only at high noise ($b_6$--$b_8$).
    \textbf{Middle:} Incorporating the $\mathrm{Beta}(1.5,1)$ prior $r_0(t)$ (\cref{eq:flow-time-cdf}), joint optimization decouples the continuous flow-time density $\pi^\star(t\mid i)$ per task, whereas a task-shared \emph{Flow only} marginal $r^\star(t)$ (dotted black) cancels opposing task preferences and collapses toward $r_0(t)$.
    \textbf{Right:} Predicted alignment gain $G_j(q^\star)$ (\emph{Flow only} $\to$ \emph{Task only} $\to$ \emph{Task--flow joint}, \textbf{$2.09\times$--$2.38\times$} mean gain) closely mirrors the rollout progression in \cref{tab:abc-sim-controller-ablation}.}
    \label{fig:flow-time-schedule}
\end{figure*}

\begin{figure*}[t]
    \centering
    \includegraphics[width=\textwidth]{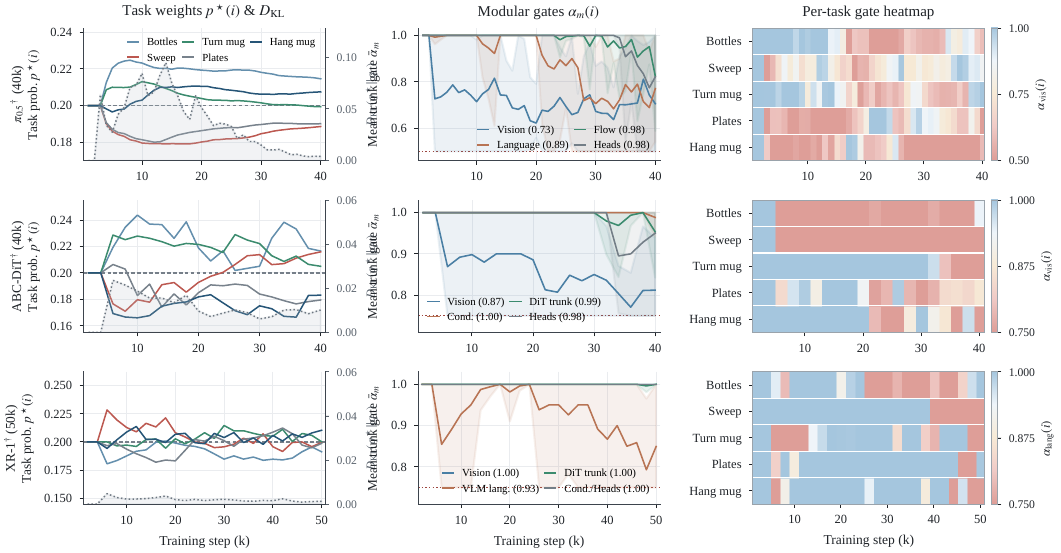}
    \caption{\textbf{Temporal evolution of SuGA's controller weights and modular trunk gates across backbones on ABC-Sim.}
    Rows correspond to $\pi_{0.5}^{\dagger}$ (top, 40k steps), ABC-DiT$^{\dagger}$ (middle, 40k steps), and XR-1$^{\dagger}$ (bottom, 50k steps; \emph{off (Econ.)} diagnostic run).
    \textbf{Left:} Adapted task probabilities $p^\star(i)$ (solid; uniform prior $p_0(i)=0.20$ dashed) and controller KL divergence $D_{\mathrm{KL}}(q^\star\Vert q_0)$ (shaded gray, right axis) track non-stationary transfer on conflicted backbones while remaining near-uniform ($D_{\mathrm{KL}}\le 0.005$) on XR-1$^{\dagger}$.
    \textbf{Middle:} Shared-gradient trunk gates $\alpha^{(m)}_i$ averaged across tasks per module (solid) with min--max task envelopes (shaded) and gate floor $\alpha_{\min}$ (dotted red); on XR-1$^{\dagger}$, probe-implied gates remain open at $1.00$ across three of four modules ($\bar{\alpha}_{\mathrm{lang}}=0.93$).
    \textbf{Right:} Task-by-step gate heatmaps for the most dynamically throttled module of each backbone ($\alpha^{(\mathrm{vis})}_i$ for $\pi_{0.5}^{\dagger}$ and ABC-DiT$^{\dagger}$; $\alpha^{(\mathrm{lang})}_i$ for XR-1$^{\dagger}$).}
    \label{fig:temporal-evolution}
\end{figure*}

\paragraph{Why joint scheduling beats marginal control.}
Opposing noise-regime preferences across skills explain why separate task or
flow marginals underperform (\cref{fig:flow-time-schedule}). At both 10k and 20k
steps on ABC-Sim, donor skills (\emph{Turn mug}, \emph{Hang mug}) exhibit strong
positive cell utility $\phi_{\mu^\star}(i,b)$ only at high noise ($b_6$--$b_8$),
whereas precision recipients (\emph{Bottles}, \emph{Sweep}) align positively in
low-noise refinement bins ($b_1$--$b_3$). A task-shared \emph{Flow only} marginal
$r^\star(t)$ averages over these opposing signs and collapses back toward
$r_0(t)$, while \emph{Task only} reweighting wastes donor updates on conflicting
low-noise bins. Jointly optimizing $q^\star(i,b)$ decouples $\pi^\star(t\mid i)$
per task, increasing predicted alignment gain $G_j(q^\star)$ by
$2.09\times$--$2.38\times$ over \emph{Task only} in direct agreement with
\cref{tab:abc-sim-controller-ablation}.

\paragraph{Self-modulating curricula and trunk gates.}
Controller divergence and modular gates scale automatically with underlying
conflict without manual schedules (\cref{fig:temporal-evolution}). On conflicted
$\pi_{0.5}^{\dagger}$ and ABC-DiT$^{\dagger}$, $D_{\mathrm{KL}}(q^\star\Vert q_0)$
rises during mid-training feature reorganization before relaxing near
convergence, while soft gates $\alpha^{(m)}_i\in[\alpha_{\min},1]$ damp
sustained perceptual drift ($\bar{\alpha}_{\mathrm{vis}}=0.73$ on
$\pi_{0.5}^{\dagger}$) and mid-training bursts without freezing cooperative
modules ($\bar{\alpha}\ge 0.98$ on ABC-DiT$^{\dagger}$'s DiT trunk and action
head). Under XR-1$^{\dagger}$'s broad simulation prior, $D_{\mathrm{KL}}\le
0.005$ and probe-implied gates stay at $1.00$ across three of four modules
($\bar{\alpha}_{\mathrm{lang}}=0.93$), avoiding unnecessary intervention when
gradients already align.

\subsection{Conflict diagnostics and regimes~(Q5b)}
\label{app:conflict-diagnostics}

\begin{figure*}[t]
    \centering
    \includegraphics[width=\textwidth]{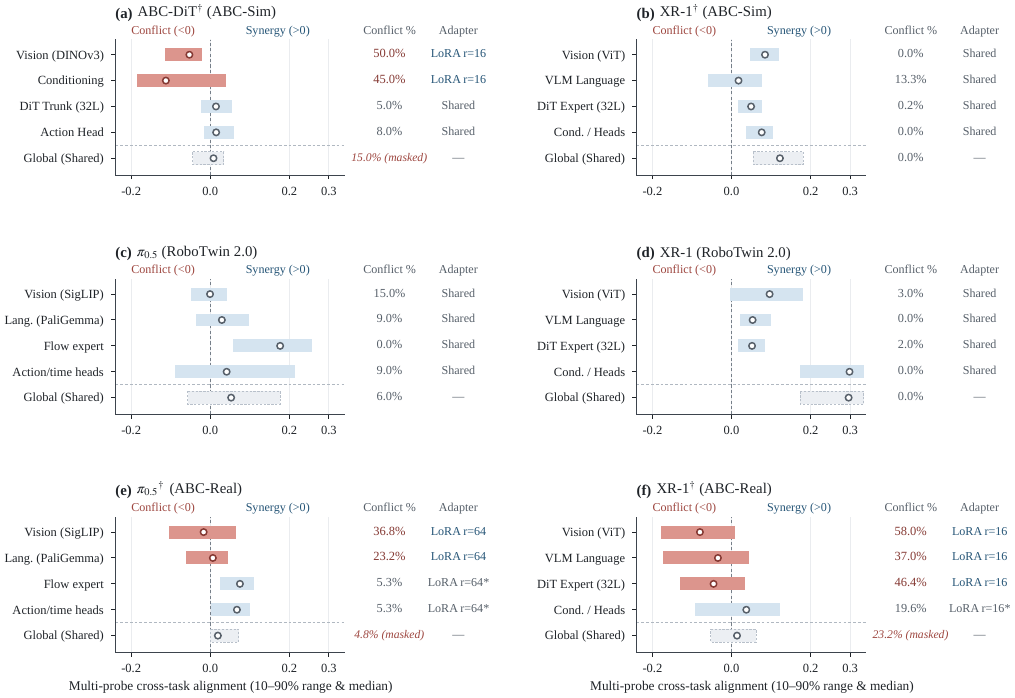}
    \caption{\textbf{Module-conflict diagnostics across backbones, pretraining priors, and target benchmarks (ABC-Sim, RoboTwin~2.0, and ABC-Real).}
    Horizontal bars show the 10--90\% range and median (white circle) of worst-target cross-task cosine alignment alongside pairwise conflict rates (\emph{Conflict \%}; $>20\%$ flags surgical conflict) and adapter scopes.
    \textbf{(a)}~On ABC-DiT$^{\dagger}$ (ABC-Sim), an in-domain 20-task prior keeps the $1.9\text{B}$ \emph{DiT Trunk} and \emph{Action Head} synergistic while localizing conflict in \emph{Vision} and \emph{Conditioning} ($45\%$--$50\%$), prescribing \emph{Vision+Cond.} LoRA ($+0.15\%$ active params).
    \textbf{(b)}~On XR-1$^{\dagger}$ (ABC-Sim), a broad 5B multi-embodiment prior keeps all module medians positive with minimal conflict ($0\%$--$13\%$), diagnosing \emph{Shared} (\emph{off (Econ.)}), while \emph{All Mod.} LoRA adds optional per-task refinement.
    \textbf{(c,d)}~On RoboTwin~2.0 under heavy visual domain randomization, every shared module stays below the $20\%$ surgical conflict threshold ($\le 15\%$ on $\pi_{0.5}$ with $0\%$ conflict and $+0.18$ median in \emph{Flow expert}; $0\%$--$3\%$ across all modules on XR-1), diagnosing \emph{Shared} ($0$ LoRA parameters, controller-only SuGA).
    \textbf{(e,f)}~On physical ABC-Real, natural task conflict combined with domain gap from pretraining priors triggers severe conflict in \emph{Vision}/\emph{Language} on $\pi_{0.5}^{\dagger}$ ($37\%$/$23\%$) and across \emph{Vision} ($58\%$), \emph{DiT} ($46\%$), and \emph{VLM Language} ($37\%$) on XR-1$^{\dagger}$ even while global medians stay positive and mask interference ($*$: \emph{All Mod.} deployed on ABC-Real while online gates keep synergistic modules open).}
    \label{fig:cross-benchmark-conflict}
\end{figure*}

\paragraph{Conflict localization across priors and domain gaps.}
Because single-checkpoint snapshots can reflect early transients and raw cells
$(j,i,b)$ include flow-time variance already resolved by $\pi^\star(b\mid i)$,
we evaluate schedule-integrated alignment
$\sum_{b=1}^{B}\pi^\star(b\mid i)\bar{A}^{(m)}_{j,i,b}$ on shared
trunk weights across probes (\cref{fig:cross-benchmark-conflict}),
explaining the cross-backbone behavior in \cref{sec:abc-sim,sec:robotwin,sec:abc-real}:
\begin{itemize}
    \item \textbf{Multi-module vs.\ localized simulation conflict ($\pi_{0.5}^{\dagger}$ vs.\ ABC-DiT$^{\dagger}$):}
    On $\pi_{0.5}^{\dagger}$, embodiment gap from its pretraining prior combines
    with task clashes to produce sustained \emph{Vision}/\emph{Language}
    conflict plus mid-training \emph{Flow}/\emph{Heads} bursts
    (\cref{fig:gradient-alignment}c; \cref{fig:temporal-evolution}, top),
    rewarding all-module adaptation. On ABC-DiT$^{\dagger}$
    (\cref{fig:cross-benchmark-conflict}a), pretrained directly on 20 ABC-Sim
    tasks, conflict localizes to \emph{Vision} (\texttt{DINOv3}; $50\%$) and
    \emph{Conditioning} ($45\%$) while the $1.9\text{B}$ \emph{DiT Trunk} and
    \emph{Action Head} stay cooperative ($\le 8\%$ conflict).
    \item \textbf{In-domain synergy under visual randomization (RoboTwin~2.0):}
    On RoboTwin~2.0 (\cref{fig:cross-benchmark-conflict}c,d), all shared modules
    stay below the $20\%$ conflict threshold on both $\pi_{0.5}$ ($\le 15\%$
    conflict; $0\%$ in \emph{Flow expert} with $+0.18$ median) and XR-1
    ($0\%$--$3\%$ conflict across \emph{Vision}, \emph{VLM Language}, \emph{DiT},
    and \emph{Cond./Heads}), confirming that a fully shared trunk with $0$ added
    LoRA parameters suffices while the forward controller harvests cross-task
    transfer.
    \item \textbf{Broad simulation prior vs.\ physical domain gap (XR-1$^{\dagger}$ and $\pi_{0.5}^{\dagger}$):}
    On ABC-Sim (\cref{fig:cross-benchmark-conflict}b), XR-1$^{\dagger}$'s 5B
    multi-embodiment prior keeps every module median positive ($0\%$--$13\%$
    conflict). On physical ABC-Real (\cref{fig:cross-benchmark-conflict}e,f),
    however, coarse \emph{Lego} sorting clashes with millimeter-tolerance
    \emph{Pens}/\emph{Caps} manipulation under crowd-sourced optical and contact
    gaps---triggering heavy \emph{Vision}/\emph{Language} conflict on
    $\pi_{0.5}^{\dagger}$ ($37\%$/$23\%$) and broad conflict on XR-1$^{\dagger}$
    across \emph{Vision} ($58\%$), \emph{DiT} ($46\%$), and \emph{VLM Language}
    ($37\%$) even while global medians remain positive and mask interference
    ($4.8\%$ and $23.2\%$ global conflict).
\end{itemize}

\paragraph{Three-regime surgical prescription.}
Synthesizing across all three benchmarks and backbones
(\cref{fig:gradient-alignment}c, \cref{fig:cross-benchmark-conflict}a--f)
distills three actionable post-training regimes:
\begin{enumerate}
    \item \textbf{Regime 1 --- In-domain synergy (RoboTwin~2.0 on $\pi_{0.5}$, XR-1; \cref{fig:cross-benchmark-conflict}c,d):}
    Shared trunk modules align ($0\%$ conflict in \emph{Flow expert} on
    $\pi_{0.5}$; $0\%$--$3\%$ across all modules on XR-1) while per-task demos
    underfit visual variation $\implies$ \emph{forward controller only} ($0\%$
    added parameters), lifting randomized SR by $+8.4$ and $+12.8$ points
    (\cref{sec:robotwin}).
    \item \textbf{Regime 2 --- In-domain broad prior (ABC-Sim on ABC-DiT$^{\dagger}$, XR-1$^{\dagger}$; \cref{fig:cross-benchmark-conflict}a,b):}
    Strong prior coverage keeps conflict perceptual/conditioning-localized
    (ABC-DiT$^{\dagger}$) or minimal (XR-1$^{\dagger}$) $\implies$
    \emph{targeted or minimal surgery} (\emph{Vision+Cond.} LoRA at $+0.15\%$
    active params on ABC-DiT$^{\dagger}$; shared trunk with optional routed
    refinement on XR-1$^{\dagger}$; \cref{app:econ-ablation}).
    \item \textbf{Regime 3 --- Natural task conflict and prior domain gap (ABC-Sim $\pi_{0.5}$/$\pi_{0.5}^{\dagger}$ and ABC-Real $\pi_{0.5}^{\dagger}$/XR-1$^{\dagger}$; \cref{fig:gradient-alignment}c, \cref{fig:cross-benchmark-conflict}e,f):}
    Incompatible precision demands plus prior domain gap trigger multi-module
    conflict ($37\%$--$58\%$) $\implies$ \emph{full forward + backward SuGA}
    ($+1.0\%$--$4.2\%$ active params) to rescue collapsed skills and surpass
    specialists (\cref{sec:abc-sim,sec:abc-real}).
\end{enumerate}

\begin{table*}[t]
    \centering
    \small
    \sugatabstyle
    \setlength{\tabcolsep}{6.0pt}
    \caption{\textbf{Full ABC-Sim ablation comparing surgical conflict-diagnosed economical (\emph{Econ.}) vs.\ full (\emph{All Mod.}) adaptation}
    (strict success, \%, ${}^{\dagger}$RTC). In each backbone, the \emph{Econ.}
    scope adapts \emph{only} the modules flagged with persistent negative
    alignment by our surgical conflict probe (\cref{fig:gradient-alignment}c,
    \cref{fig:cross-benchmark-conflict}a,b): \emph{VLM} on $\pi_{0.5}$ and
    $\pi_{0.5}^{\dagger}$, \emph{Vision+Cond.} on ABC-DiT$^{\dagger}$, and
    \emph{off} ($0$ LoRA parameters) on XR-1$^{\dagger}$. Adapter breadth
    cleanly tracks conflict breadth across regimes.}
    \label{tab:abc-sim-full}
    \begin{tabular}{@{}lllcrrrrrr@{}}
        \toprule
                                                &         &                             &       & \multicolumn{6}{c}{\textbf{Strict SR} (\%)} \\
        \cmidrule(lr){5-10}
        Policy                                  & Method  & Routed LoRA                 & Steps & Bottles     & Sweep       & Turn mug    & Plates      & Hang mug    & Avg.\\
        \midrule
        \rowcolor{refrow} $\pi_{0.5}$           & ST      & off                         & 20k   & 88          & 52          & 34          & 76          & 31          & 56.2\\
        $\pi_{0.5}$                             & MT      & off                         & 40k   & 76          & 2           & 36          & 41          & 30          & 37.0\\
        $\pi_{0.5}$                             & MT+SuGA & VLM (Econ.)                 & 40k   & 77          & 1           & 41          & \textbf{53} & 30          & 40.4\\
        $\pi_{0.5}$                             & MT+SuGA & All Mod.\ (Full)            & 40k   & \textbf{91} & \textbf{4}  & \textbf{53} & 52          & \textbf{34} & \textbf{46.8}\\
        \midrule
        \rowcolor{refrow} $\pi_{0.5}^{\dagger}$ & ST      & off                         & 20k   & 86          & 55          & 50          & 83          & 40          & 62.8\\
        $\pi_{0.5}^{\dagger}$                   & MT      & off                         & 40k   & \textbf{91} & 2           & 54          & 57          & \textbf{41} & 49.0\\
        $\pi_{0.5}^{\dagger}$                   & MT+SuGA & VLM (Econ.)                 & 40k   & 85          & 20          & 59          & \textbf{70} & 34          & 53.6\\
        $\pi_{0.5}^{\dagger}$                   & MT+SuGA & All Mod.\ (Full)            & 40k   & 90          & \textbf{35} & \textbf{64} & 69          & 32          & \textbf{58.0}\\
        \midrule
        \rowcolor{refrow} ABC-DiT$^{\dagger}$   & MT-All  & off                         & 200k  & 91          & 5           & 50          & 74          & 39          & 51.8\\
        \rowcolor{refrow} ABC-DiT$^{\dagger}$   & ST      & off                         & 25k   & 90          & 15          & 55          & 75          & 40          & 55.0\\
        ABC-DiT$^{\dagger}$                     & MT      & off                         & 40k   & 80          & 0           & 50          & 65          & \textbf{40} & 47.0\\
        ABC-DiT$^{\dagger}$                     & MT+SuGA & Vision+Cond.\ (Econ.)       & 40k   & 87          & 12          & \textbf{69} & 67          & 37          & 54.4\\
        ABC-DiT$^{\dagger}$                     & MT+SuGA & All Mod.\ (Full)            & 40k   & \textbf{90} & \textbf{20} & 55          & \textbf{70} & 38          & \textbf{54.6}\\
        \midrule
        \rowcolor{refrow} XR-1$^{\dagger}$      & ST      & off                         & 30k   & 96          & 80          & 38          & 80          & 42          & 67.2\\
        XR-1$^{\dagger}$                        & MT      & off                         & 50k   & 94          & 70          & 48          & \textbf{84} & \textbf{46} & 68.4\\
        XR-1$^{\dagger}$                        & MT+SuGA & off (Econ.)                 & 50k   & \textbf{98} & 68          & 48          & 80          & 44          & 67.6\\
        XR-1$^{\dagger}$                        & MT+SuGA & All Mod.\ (Full)            & 50k   & 96          & \textbf{76} & \textbf{68} & 72          & 42          & \textbf{70.8}\\
        \bottomrule
    \end{tabular}
\end{table*}

\subsection{Surgical economical vs.\ full adaptation~(Q5b)}
\label{app:econ-ablation}

To verify whether the conflict profile logged by an initial LoRA-free SuGA run
(\cref{fig:cross-benchmark-conflict}) accurately prescribes minimal
parameter-efficient scopes, \cref{tab:abc-sim-full} compares \emph{All Mod.\
(Full)} against \emph{economical (\emph{Econ.})} scopes that attach routed LoRA
\emph{only} to persistently conflicted modules:
\begin{itemize}
    \item \textbf{Localized conflict (ABC-DiT$^{\dagger}$, Regime~2):}
    Adapting only \emph{Vision+Cond.\ (Econ.)} while keeping the cooperative
    $1.9\text{B}$ \emph{DiT Trunk} shared recovers \textbf{93\%} of the
    \emph{ST}--\emph{MT} deficit ($47.0\%\!\to\!\mathbf{54.4\%}$) and beats
    \emph{ST} by $+14$ points on \emph{Turn mug} ($69\%$ vs.\ $55\%$), matching
    \emph{All Mod.\ (Full)} ($54.6\%$, $95\%$ recovery) within $0.2$ points at
    \textbf{$8.0\times$ fewer} adapter parameters ($+0.15\%$ vs.\ $+1.17\%$
    active; \cref{tab:compute-overhead}).
    \item \textbf{Minimal conflict under a 5B prior (XR-1$^{\dagger}$, Regime~2):}
    Consistent with $\le 13\%$ module conflict
    (\cref{fig:cross-benchmark-conflict}b), controller-only \emph{off (Econ.)}
    ($0$ LoRA parameters, $67.6\%$) stays close to shared \emph{MT} ($68.4\%$)
    with $D_{\mathrm{KL}}\le 0.005$ (\cref{fig:temporal-evolution}, bottom),
    while \emph{All Mod.\ (Full)} supplies optional per-task capacity to reach
    $\mathbf{70.8\%}$ ($+30$ over \emph{ST} on \emph{Turn mug}).
    \item \textbf{Broad multi-module conflict ($\pi_{0.5}$, $\pi_{0.5}^{\dagger}$, Regime~3):}
    \emph{VLM (Econ.)} already lifts naive \emph{MT} at half the adapter size
    ($37.0\%\!\to\!40.4\%$ on $\pi_{0.5}$; $49.0\%\!\to\!53.6\%$ on
    $\pi_{0.5}^{\dagger}$, rescuing \emph{Sweep} to $20\%$ and \emph{Plates} to
    $\mathbf{70\%}$). Because mid-training conflict bursts also hit \emph{Flow
    expert} and \emph{Heads} (\cref{fig:temporal-evolution}, top),
    \emph{All Mod.\ (Full)} adds $+6.4$ points without RTC ($\mathbf{46.8\%}$)
    and $+4.4$ points with RTC ($\mathbf{58.0\%}$, \emph{Sweep} at
    $\mathbf{35\%}$).
\end{itemize}

\subsection{Parameter, storage, and probe efficiency~(Q5c)}
\label{app:efficiency}

\begin{table*}[t]
    \centering
    \small
    \sugatabstyle
    \setlength{\tabcolsep}{0pt}
    \caption{\textbf{Parameter and checkpoint storage efficiency on five-task ABC-Sim}
    ($T=5$ tasks, ${}^{\dagger}$RTC; $r{=}64$ routed LoRA on $\pi_{0.5}^{\dagger}$ and $r{=}16$ on ABC-DiT$^{\dagger}$/XR-1$^{\dagger}$; model-weight checkpoints in bf16 for $\pi_{0.5}^{\dagger}$/XR-1$^{\dagger}$ and fp32 for ABC-DiT$^{\dagger}$). Relative to naive \emph{MT}, SuGA adds $0\%$--$4.18\%$ active parameters per forward pass and stores a single multi-task checkpoint \textbf{$4.11\times$--$5.00\times$} smaller than $5\times\text{\emph{ST}}$ specialists.}
    \label{tab:compute-overhead}
    \begin{tabular*}{\textwidth}{@{\extracolsep{\fill}}lllrrrrrr@{}}
        \toprule
        Policy                & Method  & Routed LoRA               & Params & LoRA / Task     & 5-Task LoRA      & Ckpt. & vs.\ $5{\times}$ & Avg.\\[-1pt]
                              &         & (\cref{tab:abc-sim-full}) & (B)    & (M, Active)     & (M, Added)       & (GB)  & ST               & SR (\%)\\
        \midrule
        $\pi_{0.5}^{\dagger}$ & MT      & off                       & 3.62   & --              & --               & 7.47  & $5.00\times$     & 49.0\\
        $\pi_{0.5}^{\dagger}$ & MT+SuGA & VLM (Econ.)               & 4.01   & 78.4 (+2.17\%)  & 392.2 (+10.84\%) & 8.26  & $4.52\times$     & 53.6\\
        $\pi_{0.5}^{\dagger}$ & MT+SuGA & All Mod.\ (Full)          & 4.37   & 151.0 (+4.18\%) & 755.2 (+20.88\%) & 9.08  & $4.11\times$     & \textbf{58.0}\\
        \midrule
        ABC-DiT$^{\dagger}$   & MT      & off                       & 2.02   & --              & --               & 8.06  & $5.00\times$     & 47.0\\
        ABC-DiT$^{\dagger}$   & MT+SuGA & Vision+Cond.\ (Econ.)     & 2.03   & 2.95 (+0.15\%)  & 14.7 (+0.73\%)   & 8.12  & $4.96\times$     & 54.4\\
        ABC-DiT$^{\dagger}$   & MT+SuGA & All Mod.\ (Full)          & 2.13   & 23.6 (+1.17\%)  & 118.1 (+5.86\%)  & 8.54  & $4.72\times$     & \textbf{54.6}\\
        \midrule
        XR-1$^{\dagger}$      & MT      & off                       & 5.11   & --              & --               & 11.00 & $5.00\times$     & 68.4\\
        XR-1$^{\dagger}$      & MT+SuGA & off (Econ.)               & 5.11   & --              & --               & 11.00 & $5.00\times$     & 67.6\\
        XR-1$^{\dagger}$      & MT+SuGA & All Mod.\ (Full)          & 5.37   & 53.0 (+1.04\%)  & 264.9 (+5.19\%)  & 11.54 & $4.77\times$     & \textbf{70.8}\\
        \bottomrule
    \end{tabular*}

    \vspace{0.9em}

    \caption{\textbf{Training throughput and alignment-probe overhead on five-task ABC-Sim}
    (${}^{\dagger}$RTC; $B_{p}$: per-GPU probe micro-batch size; each probe at interval $K{=}2000$ executes $S_{\mathrm{probe}}{=}TM_{\mathrm{val}}{+}CM_{\mathrm{tr}}$ backward micro-steps across $T{=}5$ validation tasks and $C{=}TB{=}40$ source cells, sharded across all GPUs while caching vision/VLM states across $B{=}8$ bins; probe share is $T_{\mathrm{probe}}/(K T_{\mathrm{step}} + T_{\mathrm{probe}})$). SuGA incurs \textbf{zero} controller or gating latency at deployment.}
    \label{tab:training-speed-overhead}
    \begin{tabular*}{\textwidth}{@{\extracolsep{\fill}}lllccrccrr@{}}
        \toprule
        Policy                & Method  & Routed LoRA               & GPUs          & BS          & Train & $B_{p}$ & $S_{\mathrm{probe}} = T M_{\mathrm{val}} + C M_{\mathrm{tr}}$ & Step & Probe\\[-1pt]
                              &         & (\cref{tab:abc-sim-full}) &               & (Glob./GPU) & Steps &         & (Val + Src Micro-Steps)                                       & (s)  & Share\\
        \midrule
        $\pi_{0.5}^{\dagger}$ & MT      & off                       & $8\times$H200 & 256 / 32    & 40k   & --      & --                                                            & 1.63 & --\\
        $\pi_{0.5}^{\dagger}$ & MT+SuGA & VLM (Econ.)               & $8\times$H200 & 256 / 32    & 40k   & 32      & $60 = 5{\times}4 + 40{\times}1$                               & 1.72 & 1.0\%\\
        $\pi_{0.5}^{\dagger}$ & MT+SuGA & All Mod.\ (Full)          & $8\times$H200 & 256 / 32    & 40k   & 32      & $60 = 5{\times}4 + 40{\times}1$                               & 1.87 & 0.9\%\\
        \midrule
        ABC-DiT$^{\dagger}$   & MT      & off                       & $4\times$H200 & 180 / 45    & 40k   & --      & --                                                            & 0.26 & --\\
        ABC-DiT$^{\dagger}$   & MT+SuGA & Vision+Cond.\ (Econ.)     & $4\times$H200 & 180 / 45    & 40k   & 45      & $60 = 5{\times}4 + 40{\times}1$                               & 0.33 & 1.0\%\\
        ABC-DiT$^{\dagger}$   & MT+SuGA & All Mod.\ (Full)          & $4\times$H200 & 180 / 45    & 40k   & 45      & $60 = 5{\times}4 + 40{\times}1$                               & 0.38 & 0.9\%\\
        \midrule
        XR-1$^{\dagger}$      & MT      & off                       & $8\times$H200 & 48 / 6      & 50k   & --      & --                                                            & 0.51 & --\\
        XR-1$^{\dagger}$      & MT+SuGA & off (Econ.)               & $8\times$H200 & 48 / 6      & 50k   & 6       & $120 = 5{\times}8 + 40{\times}2$                              & 0.69 & 5.8\%\\
        XR-1$^{\dagger}$      & MT+SuGA & All Mod.\ (Full)          & $8\times$H200 & 48 / 6      & 50k   & 6       & $120 = 5{\times}8 + 40{\times}2$                              & 0.72 & 5.4\%\\
        \bottomrule
    \end{tabular*}
\end{table*}

\paragraph{Parameter and checkpoint storage efficiency.}
Relative to shared \emph{MT} checkpoints, SuGA adds only $0\%$--$4.18\%$ active
parameters per forward pass and stores one consolidated policy
\textbf{$4.11\times$--$5.00\times$} smaller than $5\times\text{\emph{ST}}$
specialist ensembles (\cref{tab:compute-overhead}). Adapting only
conflict-diagnosed modules cuts five-task adapter size by \textbf{$8.0\times$}
on ABC-DiT$^{\dagger}$ ($+0.15\%$ active params, $8.12\text{ GB}$ vs.\
$8.06\text{ GB}$) with virtually identical success, and halves adapter size on
$\pi_{0.5}^{\dagger}$ (\emph{VLM}) at $+6\%$ step time.

\paragraph{Training throughput and zero-latency deployment.}
Sharding the $S_{\mathrm{probe}}=T M_{\mathrm{val}}+C M_{\mathrm{tr}}$ backward
micro-steps across GPUs and caching timestep-independent vision/VLM prefixes
across $B=8$ bins keeps periodic probing ($K=2000$) to \textbf{$0.9\%$--$1.0\%$}
of wall-time on $\pi_{0.5}^{\dagger}$ and ABC-DiT$^{\dagger}$ and
\textbf{$5.4\%$--$5.8\%$} on video-decoded XR-1$^{\dagger}$
(\cref{tab:training-speed-overhead}). Because both the curriculum controller and
trunk gates act only during training, deployment executes only the active task's
LoRA branch (or fuses it into $W_m$ per task segment) with \textbf{zero}
inference latency overhead.

\end{document}